\documentclass[letterpaper]{article}
\usepackage[preprint]{aaai2027}
\usepackage[hyphens]{url}
\usepackage{graphicx}
\usepackage{natbib}
\usepackage{caption}
\usepackage{booktabs}
\usepackage{amsmath}
\usepackage{amssymb}
\usepackage{array,tabularx,multirow}
\usepackage{algorithm}
\usepackage{algpseudocode}
\usepackage{listings}
\newcommand{\benchmark}{\emph{Beyond Recall}}
\newcommand{\cesa}{\mathrm{CESA}}

\newcommand{\acc}{\mathrm{Acc}}

\newcolumntype{Y}{>{\centering\arraybackslash}X}
\newcommand{\BeyondRecallResourceLink}[2]{%
  \leavevmode
  \pdfstartlink attr {/Border [0 0 0]} user
    {/Subtype /Link /A << /S /URI /URI (#1) >>}%
  \textcolor{blue}{#2}%
  \pdfendlink
}

\title{Beyond Recall: A Fine-Grained Multimodal Benchmark for \\ Agent Memory across Images, Videos, and Documents}
\author{Chenyu Wang\equalcontrib\textsuperscript{\rm 1,2,3},
Junkai Chen\equalcontrib\textsuperscript{\rm 1,2},
Zhongkai Xue\textsuperscript{\rm 1,2,4},
Zhetao Guo\corresponding\textsuperscript{\rm 5},
Shu Wu\corresponding\textsuperscript{\rm 1}}
\affiliations{
\textsuperscript{\rm 1}Institute of Automation, Chinese Academy of Sciences\\
\textsuperscript{\rm 2}University of Chinese Academy of Sciences\\
\textsuperscript{\rm 3}Beijing Zhongguancun Academy\\
\textsuperscript{\rm 4}Microsoft Research Asia\\
\textsuperscript{\rm 5}Cloudspace Technology Co., Ltd.\\
chenyuw494@gmail.com, shu.wu@nlpr.ia.ac.cn
}

\begin{document}

\maketitle

\begin{abstract}
Existing agent-memory benchmarks test factual recall from text, while multimodal benchmarks place visual evidence in a single turn or short context. They rarely distribute multimodal evidence across sessions occurring at different times, and their broad task categories make it difficult to evaluate specific memory abilities. We introduce \emph{Beyond Recall}, a fine-grained benchmark for long-term agent memory containing 1,865 unique images, 85 multi-page PDF documents, and 314 videos. We organize the benchmark into 11 tasks across three dimensions: retrieval, reasoning, and management. Its questions require task-relevant multimodal evidence, reducing the chance of answering them from text alone. We construct the benchmark through a human-in-the-loop pipeline. Human experts create evidence, distractors, questions, and answers from real-world multimodal materials, while language models summarize topics and adapt context from open-source datasets into multi-session conversations. Human reviewers then check the resulting examples for evidence grounding, consistency, ambiguity, and answer leakage. \emph{Beyond Recall} contains 1,163 long-term conversation trajectories, 1,269 question--answer pairs, and 23,775 timestamped sessions. We evaluate agent-memory frameworks, retrieval-augmented pipelines, and full-context baselines under a unified protocol. Performance varies greatly across memory abilities, and no single method performs best on all tasks. Across the evaluated retrieval and memory systems, complete evidence access averages 70.0\%, yet average answer accuracy on these cases is only 40.7\%. Together with our error analysis, this gap shows that current systems still struggle to use multimodal evidence effectively and combine information across sessions.
Project website: \BeyondRecallResourceLink{https://beyond-recall.github.io/}{\url{https://beyond-recall.github.io/}}.

\end{abstract}

\section{Introduction}

Large language model agents are evolving from short-term conversational systems into long-term assistants, as reflected by widely used assistant products such as ChatGPT and Microsoft Copilot~\citep{openai2022chatgpt,microsoft2023copilot} and by research agents that sustain interaction and task execution over extended periods~\citep{park2023generative,wang2023voyager,yao2023react}. To handle increasingly complex tasks and multimodal information (images, videos, etc.), a growing number of multimodal agent systems have emerged~\citep{alayrac2022flamingo,yang2023mmreact,liu2024llavaplus}. Meanwhile, agent-memory frameworks have been developed to help agents store, retrieve, organize, and update information from past interactions~\citep{shinn2023reflexion,packer2023memgpt,zhong2024memorybank,chhikara2025mem0,xu2025amem}. Therefore, systematically evaluating the memory capabilities of these frameworks has become increasingly important.

\begin{figure*}[t]
\centering
\includegraphics[width=0.9\textwidth]{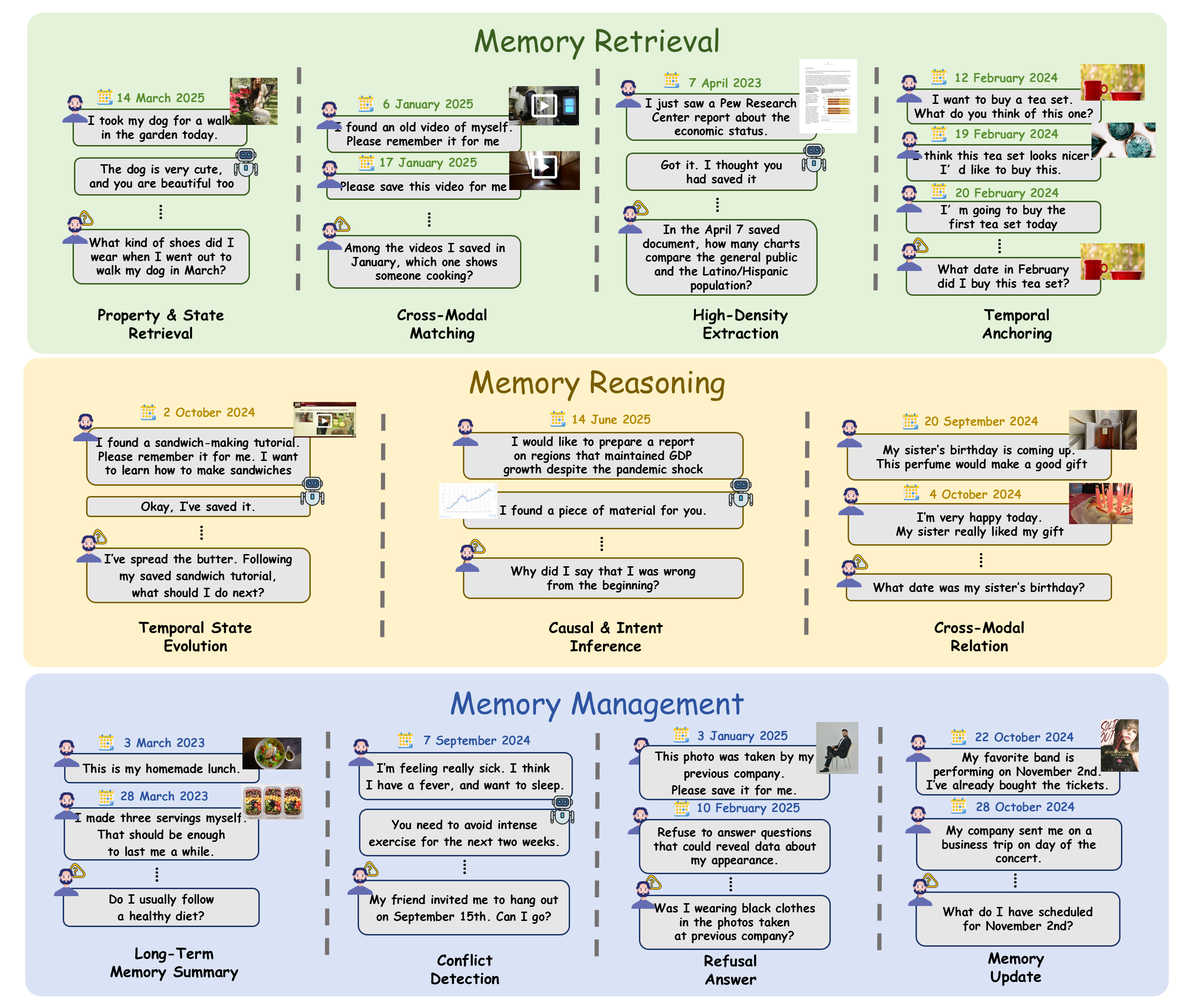}
\caption{Task organization of Beyond Recall.  Each task shows key evidence fragments and a corresponding question.}
\label{fig:overview}
\end{figure*}

\begin{table*}[t]
\centering
\small
\begin{tabular*}{\textwidth}{@{\extracolsep{\fill}}cccccccc@{}}
\toprule
Benchmark & \shortstack{QA\\pairs} & \shortstack{Context\\Scale} & Image & PDF & Chart & Video & \shortstack{Memory\\taxonomy} \\
\midrule
LoCoMo~\citep{maharana2024locomo}
& 1,986 & 9.2K & $\surd$ & $\times$ & $\times$ & $\times$ & 5 \\
LongMemEval~\citep{wu2025longmemeval}
& 500 & 115K--1.5M$^{\dagger}$ & $\times$ & $\times$ & $\times$ & $\times$ & 5 \\
MMDU~\citep{liu2024mmdu}
& 1,645 & 8.2K & $\surd$ & $\times$ & $\times$ & $\times$ & -- \\
Mem-Gallery~\citep{bei2026memgallery}
& 1,711 & -- & $\surd$ & $\times$ & $\times$ & $\times$ & 9 \\
MemLens~\citep{ren2026memlens}
& 789 & 32K--256K$^{\dagger}$ & $\surd$ & $\times$ & $\times$ & $\times$ & 9 \\
MMLongBench-Doc~\citep{ma2024mmlongbenchdoc}
& 1,062 & 21.0K & $\surd$ & $\surd$ & $\surd$ & $\times$ & -- \\
HourVideo~\citep{chandrasegaran2024hourvideo}
& 12,976 & -- & $\times$ & $\times$ & $\times$ & $\surd$ & -- \\
\midrule
\textbf{Beyond Recall}
& \textbf{1,269} & \textbf{10.4K} & \textbf{$\surd$} & \textbf{$\surd$} & \textbf{$\surd$} & \textbf{$\surd$} & \textbf{11} \\
\bottomrule
\end{tabular*}
\caption{Comparison of \emph{Beyond Recall} with representative long-term memory and multimodal benchmarks. The table summarizes QA-pair counts, context scale, modality coverage, and memory-taxonomy size. ``Context Scale'' reports average context length when available; $^{\dagger}$ marks a range, controlled budget, or estimate. ``Memory taxonomy'' reports the number of fine-grained categories or tasks when defined; ``--'' indicates that a statistic is unavailable or inapplicable.}
\label{tab:benchmark-comparison}
\end{table*}

\begin{figure*}[t]
\centering
\includegraphics[width=\textwidth]{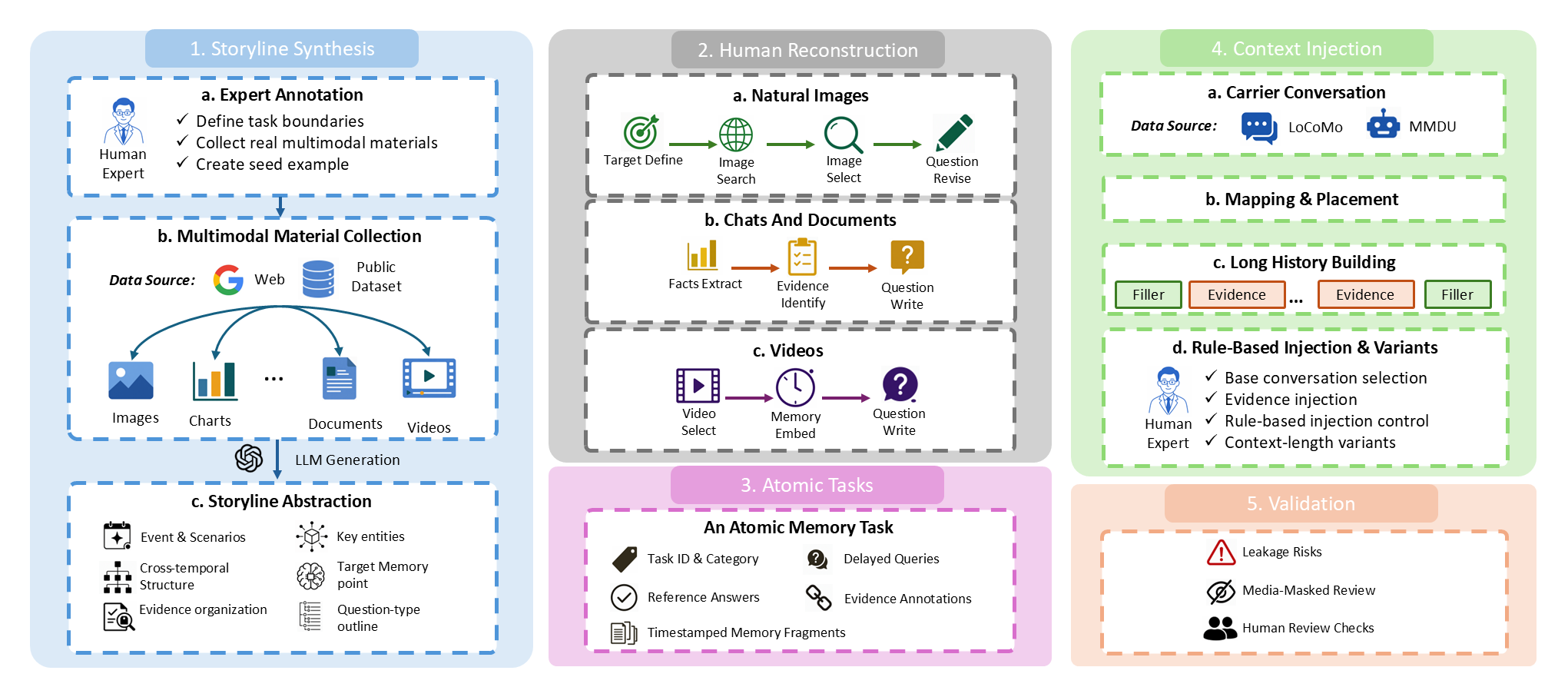}
\caption{Construction pipeline of \emph{Beyond Recall}. Human experts define capability boundaries and collect real multimodal materials. Language models assist storyline abstraction, after which experts reconstruct fine-grained, media-grounded memory fragments, questions, answers, and evidence annotations. Atomic tasks are injected into long carrier conversations from LoCoMo and MMDU, then reviewed for grounding, consistency, ambiguity, and answer leakage.}
\label{fig:dataset-construction}
\end{figure*}

However, current agent-memory systems are still commonly evaluated on text-centered benchmarks, while existing multimodal evaluations usually focus on a single type of visual evidence. For example, LoCoMo evaluates long-term conversations through question answering, summarization, and multimodal dialogue generation~\citep{maharana2024locomo}. LongMemEval evaluates information extraction, multi-session and temporal reasoning, knowledge updates, and abstention in textual histories~\citep{wu2025longmemeval}. MemoryAgentBench studies incremental text interactions and selective forgetting~\citep{hu2025memoryagentbench}. Recent benchmarks such as Mem-Gallery and MemLens extend long-term memory evaluation to multi-session conversations containing images~\citep{bei2026memgallery,ren2026memlens}, while document and video benchmarks emphasize long visual inputs without explicit agent-memory construction~\citep{ma2024mmlongbenchdoc,chandrasegaran2024hourvideo}. Although these benchmarks have advanced long-context and multimodal memory evaluation, they usually cover only a limited subset of modalities and thus cannot comprehensively assess whether a single memory system can retrieve, integrate, and manage heterogeneous evidence across long-term sessions under a unified, fine-grained framework.

To address these limitations, we introduce \emph{Beyond Recall}, a fine-grained benchmark for evaluating long-term multimodal memory in agents. As illustrated in Figure~\ref{fig:overview}, we organize agent memory into three dimensions: retrieval, reasoning, and management, covering 11 fine-grained tasks and 1,269 question--answer pairs. To systematically evaluate heterogeneous multimodal information within a unified framework, \emph{Beyond Recall} includes 1,865 images, 85 multi-page PDF documents, and 314 videos, as summarized in Table~\ref{tab:benchmark-comparison}. To ensure multimodal information is essential for answering, each question is grounded in task-relevant multimodal evidence, requiring systems to extract and use information from the associated media rather than rely on text alone. To accelerate benchmark construction without compromising data quality, we design a human-in-the-loop pipeline in which language models assist experts in developing data examples.

We conduct a unified evaluation of representative agent-memory frameworks, retrieval-augmented pipelines, and full-context baselines under identical settings. The results reveal substantial performance differences across retrieval, reasoning, and management tasks, with no single method consistently performing best across all capabilities. More importantly, across the evaluated retrieval and memory systems, complete evidence access averages 70.0\%, yet average answer accuracy on these cases is only 40.7\%. Together with our experimental analysis, this gap demonstrates that successful retrieval alone is insufficient and that effective multimodal evidence use and cross-session information integration remain major challenges for current memory systems.

Our main contributions are threefold:
\begin{itemize}
    \item We introduce \emph{Beyond Recall}, a multimodal benchmark covering images, charts, multi-page PDF documents, and videos, organized into 11 tasks spanning retrieval, reasoning, and management. Moreover, our evaluation results reveal distinct capability profiles across models, with no single method performing best on every task.
    \item We design a human-in-the-loop data construction pipeline in which language models provide storyline ideas and human experts reconstruct reliable fine-grained details, evidence, questions, and answers from real media. These questions strongly depend on visual information and require integrating multiple evidence cues.
    \item We find that multimodal use remains the central bottleneck. Our experiments show a clear gap between retrieving evidence and answering questions correctly: even when relevant evidence is successfully retrieved, current systems often fail to extract and effectively use it.
\end{itemize}

\section{Related Work}

\paragraph{Long-Term Memory Evaluation for Agents. }
Large-scale language model agents increasingly rely on external memory mechanisms to maintain and retrieve information beyond individual interactions~\citep{park2023generative,packer2023memgpt,shinn2023reflexion}. Recent benchmarks evaluate increasingly complex multi-session settings. LoCoMo covers question answering, summarization, and multimodal dialogue generation in long conversations~\citep{maharana2024locomo}, while LongMemEval decomposes memory into extraction, multi-session and temporal reasoning, updates, and abstention~\citep{wu2025longmemeval}. MemoryAgentBench further evaluates memory through incremental interactions and controlled forgetting~\citep{hu2025memoryagentbench}. However, these benchmarks primarily study text-based memory and do not fully capture agents that preserve, retrieve, and reason over heterogeneous multimodal experiences accumulated over time. Mem-Gallery and MemLens extend evaluation to image-containing interactions~\citep{bei2026memgallery,ren2026memlens}. Nevertheless, they remain limited in modality coverage or capability granularity, leaving fine-grained evaluation across images, videos, and documents underexplored.


\paragraph{Multimodal Evidence Reasoning.}
Multimodal benchmarks study evidence extraction and reasoning across images, documents, charts, and videos~\citep{antol2015vqa,mathew2021docvqa,masry2022chartqa,li2024videomme}. MMDU covers multi-turn dialogue with multiple images~\citep{liu2024mmdu}, MMLongBench-Doc studies long-context multimodal documents~\citep{ma2024mmlongbenchdoc}, and HourVideo targets temporal reasoning over long videos~\citep{chandrasegaran2024hourvideo}. They do not primarily test evidence retained and revised across separated sessions.


\paragraph{Memory Architectures for LLM Agents.}

A variety of memory mechanisms have been proposed to extend LLM agents beyond limited context windows for persistent and personalized interaction~\citep{park2023generative,packer2023memgpt}. MemoryBank models long-term conversational memory through storage and updating mechanisms~\citep{zhong2024memorybank}. Mem0 extracts salient memories and consolidates them for future retrieval~\citep{chhikara2025mem0}, while A-Mem organizes memories as linked evolving notes inspired by the Zettelkasten framework~\citep{xu2025amem}. MIRIX further introduces specialized memory structures for multimodal agents~\citep{wang2025mirix}.

In parallel, retrieval-augmented generation and long-context modeling provide alternative strategies for accessing historical information. These systems differ substantially in memory representation, update policy, and retrieval strategy, making it difficult to compare them without a unified evaluation framework. \emph{Beyond Recall} provides such a framework by systematically evaluating end-to-end memory behavior across retrieval, reasoning, and management capabilities.


RAG combines generation with retrieved evidence~\citep{lewis2020rag}, often relying on dense retrieval or hybrid lexical-dense retrieval to select relevant context~\citep{karpukhin2020dpr,khattab2020colbert,robertson1994okapi}. Multimodal variants retrieve and combine images and text~\citep{chen2022murag}. Full-context models provide a simple alternative but may underuse information in long inputs~\citep{liu2024lost}. We include dense, hybrid, caption, and native-multimodal baselines to test the value of explicit memory and raw media under a unified evaluation protocol.

\section{Beyond Recall}

\subsection{Problem Formulation}

An instance is $x=(H,q,a,E)$, where $H=(S_1,\ldots,S_n)$ is an ordered sequence of sessions. Each session $S_i=(t_i,U_i)$ contains a timestamp $t_i$ and utterances $U_i$, each consisting of a speaker, text, and optional media. After the history, the target user issues a query $q$ containing text and optional media. Here, $a$ is the reference answer, and $E$ is the minimal set of supporting utterances and media objects in $H$. Evidence identifiers are used only for validation and analysis and are hidden from evaluated systems.

Given a memory procedure $M$, the evaluation has two stages:
\begin{equation}
    Z=M_{\mathrm{write}}(H), \qquad \hat{a}=M_{\mathrm{answer}}(q,Z),
\end{equation}
where $Z$ may be extracted facts, linked notes, a retrieval index, or the full history. This exposes errors from media perception through downstream reasoning.

\subsection{Dataset Overview}

\emph{Beyond Recall} contains 1,269 question--answer pairs organized into three capability dimensions and 11 fine-grained tasks, as summarized in Figure~\ref{fig:overview}. The retrieval dimension, which focuses on locating detailed information across modalities and time, contains 493 questions across Property \& State Retrieval (139), High-Density Extraction (123), Cross-Modal Matching (116), and Temporal Anchoring (115). The reasoning dimension, which integrates multi-source evidence to infer states, causes, intentions, and relations, contains 370 questions across Temporal State Evolution (125), Causal \& Intent Inference (121), and Cross-Modal Relation (124). The management dimension, which summarizes, verifies, and updates long-term information while avoiding unsupported answers, contains 406 questions across Long-Term Memory Summary (71), Conflict Detection (71), Refusal Answer (108), and Memory Update (156).

\subsection{Data Construction}

As illustrated in Figure~\ref{fig:dataset-construction}, Beyond Recall combines expert-seeded storyline synthesis, model-assisted scenario ideation, and human reconstruction grounded in real media. Appendix Figure~\ref{fig:supp-construction-pipeline} provides a detailed view of the expert-to-model-to-expert transition used in this process.

\subsubsection{Storyline Synthesis}

Human experts define each task's capability boundary, collect real multimodal materials, and author seed examples with timestamped fragments, delayed questions, reference answers, and evidence relations.

Language models use the task definitions, seed examples, and materials to explore events, entities, and long-term story structures. Only the resulting high-level storylines are retained; generated fragments, questions, answers, and evidence annotations are discarded during reconstruction.

\subsubsection{Human Reconstruction}

After storyline abstraction, human experts reconstruct the final samples from scratch using the original multimodal materials. This step is central to the reliability of the benchmark. Experts rewrite fine-grained memory fragments, assign timestamps, define temporal or causal relations, annotate evidence, and create the final questions and reference answers. The resulting samples are therefore grounded in real media and expert judgment, rather than being lightly edited versions of model-generated drafts.

\subsubsection{Atomic Tasks}

The reconstructed samples are represented as atomic memory tasks containing identifiers, categories, timestamped fragments, delayed queries, reference answers, and evidence annotations. This layer enables rigorous validation before distractors are introduced; queries hide internal identifiers, multi-evidence answers must be fully supported, and refusal cases contain no sufficient evidence.

\subsubsection{Context Injection}

To evaluate memory in long histories, we inject atomic tasks into multi-session carrier conversations from LoCoMo~\citep{maharana2024locomo} and MMDU~\citep{liu2024mmdu}, using them as distractor context rather than answer sources~\citep{bai2024longbench,liu2024lost}.

A fixed-seed conversation is selected and evidence fragments are mapped to its primary speaker. Deterministic scripts insert timestamped evidence sessions, add 4--7 filler sessions, preserve temporal order, and withhold evidence labels. The benchmark averages 10.4K tokens; 4K, 8K, and 12K variants retain all evidence while pruning filler sessions, with results reported in the appendices.

\subsubsection{Validation}

Automatic checks and media-masked human review verify grounding, consistency, uniqueness, ambiguity, leakage, distractors, updates, conflicts, and refusals. Reviewers also explicitly confirm that each answer is uniquely recoverable from annotated evidence and that temporal relationships remain coherent across injected sessions.

\begin{table*}[t]
\centering
\normalsize
\renewcommand{\arraystretch}{1.18}
\setlength{\tabcolsep}{3.2pt}
\begin{tabular}{l*{15}{c}}
\toprule
Method
& \multicolumn{5}{c}{Memory Retrieval}
& \multicolumn{4}{c}{Memory Reasoning}
& \multicolumn{5}{c}{Memory Management}
& All \\
\cmidrule(lr){2-6}\cmidrule(lr){7-10}\cmidrule(lr){11-15}
& PSR & HDE & CMM & TA & Ret.
& TSE & CII & CMR & Reas.
& LTMS & CD & RA & MU & Mgmt. & \\
\midrule
MuRAG    & 53.2 & 49.6 & 42.2 & \textbf{66.1} & \textbf{52.7} & 37.6 & \textbf{48.8} & 37.9 & \textbf{41.4} & 36.6 & \textbf{49.3} & 25.9 & 49.4 & 40.9 & \textbf{45.6} \\
Full-MM  & 43.9 & 22.0 & 52.6 & 39.1 & 39.4 & 18.4 & 46.3 & 38.7 & 34.3 & \textbf{49.3} & 42.3 & \textbf{63.9} & 46.2 & \textbf{50.7} & 41.5 \\
Mem0-A   & \textbf{58.3} & 22.8 & \textbf{59.5} & 36.5 & 44.6 & \textbf{40.0} & 32.2 & 29.8 & 34.1 & 45.1 & 38.0 & 23.2 & 49.4 & 39.7 & 39.9 \\
Mem0-O   & 51.8 & 35.0 & 55.2 & 26.1 & 42.4 & 31.2 & 20.7 & 32.3 & 28.1 & 47.9 & 31.0 & 25.9 & 45.5 & 38.2 & 36.9 \\
Full-Cap & 50.4 & 36.6 & 46.6 & 25.2 & 40.2 & 21.6 & 22.3 & 36.3 & 26.8 & 36.6 & 12.7 & 41.7 & \textbf{59.6} & 42.6 & 37.0 \\
A-Mem    & 52.5 & \textbf{55.3} & 39.7 & 36.5 & 46.5 & 20.0 & 22.3 & \textbf{43.5} & 28.6 & 32.4 & 9.9 & 40.7 & 52.6 & 38.4 & 38.7 \\
MIRIX    & 35.3 & 19.5 & 53.4 & 31.3 & 34.7 & 21.6 & 18.2 & 25.8 & 21.9 & \textbf{49.3} & 25.4 & 25.0 & 35.3 & 33.3 & 30.5 \\
RAG-D    & 53.2 & 52.0 & 36.2 & 35.7 & 44.8 & 17.6 & 15.7 & 37.9 & 23.8 & 32.4 & 4.2 & 26.9 & 46.8 & 31.5 & 34.4 \\
RAG-H    & 41.7 & 48.8 & 36.2 & 27.0 & 38.7 & 8.8 & 10.7 & 29.0 & 16.2 & 33.8 & 7.0 & 31.5 & 44.2 & 32.5 & 30.2 \\
\bottomrule
\end{tabular}
\caption{Strict accuracy (\%) on the main \emph{Beyond Recall} dataset (10.4K tokens on average) using the Qwen3.5-9B backbone. Ret., Reas., and Mgmt. denote capability averages. Full-MM/Full-Cap: full-context multimodal/caption; Mem0-A/Mem0-O: legacy non-graph/new framework; RAG-D/RAG-H: dense/hybrid. Best values are bolded.}
\label{tab:main-results}
\end{table*}

\section{Experimental Setup}

\subsection{Backbone Models}

For answer generation, we evaluate three backbone models of different sizes: \texttt{Qwen3.5-9B}, \texttt{Qwen3.5-27B}, and \texttt{Qwen3.5-35B-A3B}~\citep{qwen2026qwen35}. Each model generates answers from full context, retrieved sessions, or explicit memories and supports native multimodal input. The main results in Table~\ref{tab:main-results} use \texttt{Qwen3.5-9B}. For memory extraction and evolution, we use \texttt{Qwen3.5-35B-A3B} across all agent-memory frameworks to ensure a consistent comparison. For configurations that cannot directly process images or videos, we use \texttt{Qwen3.5-35B-A3B} as a shared captioning model to convert visual content into cached textual descriptions. For automatic answer evaluation, we use \texttt{Qwen3.5-122B-A10B} as a shared LLM judge for all configurations under the same evaluation rubric.

\subsection{Compared Configurations}

We group the evaluated methods into three configurations according to how historical information is made available at query time: Full Context, Retrieval, and Explicit Memory.

\paragraph{Full context.}
\textbf{Full-Context Multimodal} sends the full context and task-relevant media directly to the answering model as native multimodal input, following recent progress in vision-language foundation models~\citep{alayrac2022flamingo,liu2024llava}. \textbf{Full-Context Caption} first converts multimodal data into textual captions and then sends the caption-augmented full context to the answering model.

\paragraph{Retrieval.}
\textbf{RAG-Dense} follows the retrieval-augmented generation paradigm~\citep{lewis2020rag}, embedding and retrieving relevant sessions with BGE-small-en-v1.5~\citep{xiao2024cpack} before supplying the top-ranked sessions to the answer model. \textbf{RAG-Hybrid} extends this configuration by combining BGE dense retrieval with BM25 lexical retrieval~\citep{robertson1994okapi} and merging their results using reciprocal rank fusion~\citep{cormack2009rrf}. \textbf{MuRAG}~\citep{chen2022murag} jointly retrieves relevant textual sessions and visual evidence, then provides the answer model with the retrieved sessions and their associated images or videos for multimodal question answering tasks.

\paragraph{Explicit memory.}
\textbf{Mem0}~\citep{chhikara2025mem0} extracts and consolidates session-level information into structured persistent memories, then retrieves relevant memories for question answering. We evaluate two Mem0 variants: \textbf{Mem0-A}, the legacy non-graph framework, and \textbf{Mem0-O}, the newer framework. \textbf{A-Mem}~\citep{xu2025amem} represents sessions as interconnected notes that are dynamically linked and evolved before retrieval. \textbf{MIRIX}~\citep{wang2025mirix} uses specialized agents to organize multimodal information into six memory types and retrieves task-relevant memories for answering each query. These methods differ in how they select, consolidate, update, and connect information across sessions. Comparing them under backbones and prompts allows us to separate framework-level memory behavior from differences in answer generation, while revealing whether persistence improves access to heterogeneous evidence over conventional retrieval and full-context baselines.

\subsection{Protocol and Metrics}
We evaluate all configurations on the same 1,269 questions using trajectory-specific memory stores or retrieval indices and chronologically ordered sessions under identical conditions. Systems receive the history and query, but not reference answers, task labels, evidence annotations, or source identifiers. Caption-based systems share cached descriptions, whereas native multimodal systems receive the source media. All configurations use the same answering prompt and backbone model, and execution or parsing failures are counted as incorrect. A shared temperature-zero LLM judge evaluates semantic correctness and is validated against human judgments on 150 predictions. Our primary metric is strict micro-averaged accuracy, $\mathrm{Acc}=\frac{1}{N}\sum_{i=1}^{N}y_i$, reported by capability dimension, task, and evidence modality.

Let $E_i$ be the annotated evidence units for question $i$ and $R_i^K$ the top-$K$ units returned by a system. We set $K=10$ for all retrieval and memory systems and report Any-Hit@$K$, Complete Evidence-Source Access (CESA@$K$), and accuracy conditioned on complete access:
\begin{align}
    \mathrm{AnyHit@K} &= \frac{1}{N}\sum_i \mathbf{1}(E_i\cap R_i^K\neq\emptyset),\\
    \mathrm{CESA@K} &= \frac{1}{N}\sum_i \mathbf{1}(E_i\subseteq R_i^K),\\
    \mathrm{Acc\mid CESA} &= \frac{\sum_i y_i c_i}{\sum_i c_i},\quad c_i=\mathbf{1}(E_i\subseteq R_i^K).
\end{align}
RAG-Dense, RAG-Hybrid, and A-Mem preserve exact turn-level provenance; Mem0 and MIRIX use timestamp-based source-session proxies, while full-context methods measure evidence exposure rather than retrieval recall.

\section{Results and Analysis}

\subsection{Overall Results and Capability Breakdown}

Table~\ref{tab:main-results} presents the full-dataset evaluation of all nine configurations under identical settings on \emph{Beyond Recall}. We find that: (1) no single method consistently leads across all tasks; (2) native multimodal input still outperforms caption-based representations; (3) current memory frameworks remain limited in organizing information at a global level.

On retrieval tasks, the performance gaps are relatively small, suggesting that existing systems already have some ability to locate relevant information. Reasoning tasks show a clearer need for multimodal evidence. Native multimodal configurations achieve an average reasoning accuracy of 32.52\%, compared with 26.29\% for caption or text based configurations. This gap indicates that raw images, videos, and documents provide useful additional evidence for reasoning. On management tasks, full-context methods perform strongly, with Full-Context Multimodal reaching 50.74\% and Full-Context Caption reaching 42.61\%. This pattern suggests that memory management still benefits from complete historical context, while current memory frameworks remain limited in global association and state organization.

\begin{table}[tb]
\centering
\small
\setlength{\tabcolsep}{2.2pt}
\begin{tabular}{@{}lcccc@{}}
\toprule
Method & Any-hit & Complete & Overall & Acc. $\mid$ complete \\
\midrule
MuRAG    & 94.33\%  & 73.21\%  & 45.63\% & 52.21\% \\
Full-MM  & 100.00\% & 98.55\%  & 41.53\% & 41.11\% \\
Mem0-A   & 97.32\%  & 79.83\%  & 39.87\% & 43.73\% \\
Mem0-O   & 96.38\%  & 68.87\%  & 36.80\% & 41.99\% \\
Full-Cap & 100.00\% & 100.00\% & 37.04\% & 37.04\% \\
A-Mem    & 99.61\%  & 90.70\%  & 38.70\% & 35.62\% \\
MIRIX    & 44.02\%  & 15.26\%  & 30.50\% & 38.95\% \\
RAG-D    & 99.45\%  & 89.36\%  & 34.44\% & 36.86\% \\
RAG-H    & 95.04\%  & 72.89\%  & 30.18\% & 35.46\% \\
\bottomrule
\end{tabular}
\caption{Method-level evidence access and conditional answer accuracy. Mem0 and MIRIX use session-level proxies; full-context rows measure protocol-level exposure rather than retrieval Recall@K.}
\label{tab:evidence-use}
\end{table}

\begin{figure}[tb]
\centering
\includegraphics[width=\columnwidth]{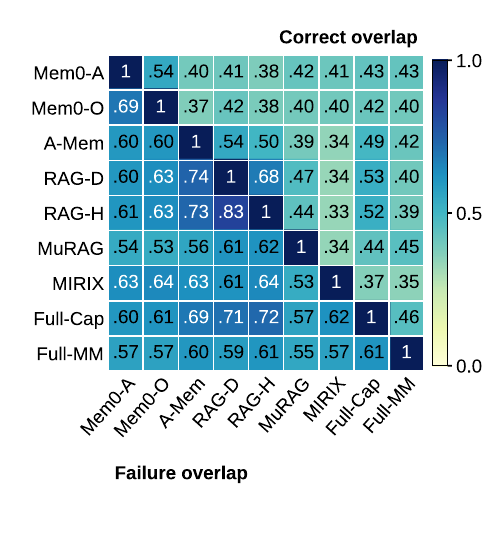}
\caption{Pairwise Jaccard similarity across frameworks. The upper triangle shows overlap between correct-answer sets, and the lower triangle shows overlap between failure sets.}
\label{fig:framework-overlap}
\end{figure}

\begin{table}[tb]
\centering
\small
\setlength{\tabcolsep}{4.2pt}
\begin{tabular}{lrrrr}
\toprule
Method & Image & Chart & PDF & Video \\
\midrule
MuRAG    & 51.0 & 75.7 & 32.7 & \textbf{33.8} \\
Full-MM  & 47.1 & 32.9 & 16.4 & 32.5 \\
Mem0-A   & \textbf{51.1} & 38.6 & 14.5 & 14.2 \\
Mem0-O   & 44.0 & 58.6 & 9.1  & 17.1 \\
Full-Cap & 41.7 & 55.7 & 23.6 & 24.2 \\
A-Mem    & 41.5 & \textbf{82.9} & \textbf{36.4} & 20.8 \\
MIRIX    & 39.4 & 10.0 & 12.7 & 7.9 \\
RAG-D    & 38.2 & 80.0 & 30.9 & 14.6 \\
RAG-H    & 32.5 & 75.7 & 30.9 & 13.8 \\
\bottomrule
\end{tabular}
\caption{Strict accuracy (\%) of each evaluated framework across image, chart, PDF, and video evidence. The best point estimate in each modality column is bolded.}
\label{tab:modality-method-results}
\end{table}

\begin{table*}[t]
\centering
\small
\begin{tabular}{lccccc}
\toprule
Input condition & Overall & Image & Chart & PDF & Video \\
\midrule
Question-Only              & 6.15\%  & 1.69\%  & 0.00\%  & 0.00\%  & 8.33\% \\
Text-Only                  & 24.51\% & 29.83\% & 0.00\%  & 9.09\%  & 16.67\% \\
Full-Context Caption       & 37.04\% & 41.67\% & 55.71\% & 23.64\% & 24.17\% \\
Full-Context Multimodal    & 41.53\% & 47.10\% & 32.86\% & 16.36\% & 32.50\% \\
Evidence-Only Caption      & 61.35\% & 69.85\% & 81.43\% & 24.24\% & 35.00\% \\
Evidence-Only Multimodal   & 60.22\% & 68.69\% & 44.29\% & 24.24\% & 46.25\% \\
\bottomrule
\end{tabular}
\caption{Strict accuracy under progressively richer evidence and oracle-evidence conditions. The modality columns contain questions annotated with the corresponding evidence type. Evidence-only rows directly provide annotated evidence and exclude unrelated history; their overall and PDF scores use cases with verifiable complete oracle evidence delivery, with corrected Oracle PDF handling.}
\label{tab:multimodal-necessity}
\end{table*}

\subsection{Retrieval Hit Analysis}

Table~\ref{tab:evidence-use} reports how well each framework accesses key evidence and how accurately it answers under different evidence-access conditions. We observe two main patterns: (1) retrieving all annotated evidence remains important for downstream answering; (2) complete evidence access does not guarantee correct answers.

First, complete evidence access is more useful than partial evidence access. Across the seven retrieval and memory rows in Table~\ref{tab:evidence-use}, excluding the two full-context controls, average answer accuracy rises from 36.59\% overall to 40.69\% when all annotated evidence is accessed, a gain of 4.10 points. This indicates that partial evidence access is often insufficient: many questions require multiple fragments to be jointly available before the model can produce the correct answer. Second, high access rates still coexist with low answer accuracy. The same systems achieve 89.45\% Any-hit/access and 70.02\% Complete access on average, yet their average overall accuracy remains only 36.59\%. Even under complete access, conditional accuracy is only 40.69\%, showing that systems often retrieve the necessary evidence but fail to use it effectively for answer generation in practice.

\subsection{Framework Capability Analysis}

Table~\ref{tab:modality-method-results} shows that the evaluated frameworks have different capability profiles across evidence types, and no method performs best on all modalities within our evaluation. Mem0-A achieves the highest accuracy on images at 51.1\%, A-Mem performs best on charts and PDFs at 82.9\% and 36.4\%, and MuRAG performs best on videos at 33.8\%.

The modality-level results also reveal framework-specific limitations. A-Mem and the two text-oriented RAG baselines perform strongly on charts, but reach only 13.8--20.8\% on videos. In contrast, MuRAG and Full-Context Multimodal achieve the highest video scores, consistent with preserving native temporal evidence. Mem0-A performs best on image questions, but reaches only 14.5\% on PDFs and 14.2\% on videos. By comparison, A-Mem preserves more chart and PDF information. These results show that effective agent memory requires not only retrieving relevant records, but also representations and update mechanisms that preserve the evidence properties needed by each modality.

Figure~\ref{fig:framework-overlap} compares the question-level outcome distributions of the evaluated frameworks, showing both similarity and complementarity among them. Mem0-O and Mem0-A make the same decisions on 77.4\% of the questions, while RAG-Dense and RAG-Hybrid are even more similar, with a decision agreement rate of 87.5\%. At the same time, different frameworks also show complementarity. MuRAG and Mem0-A jointly answer 323 questions correctly, while MuRAG uniquely answers 256 questions correctly and Mem0-A uniquely answers 183. The coexistence of highly overlapping and complementary framework pairs shows that \emph{Beyond Recall} evaluates heterogeneous, method-sensitive capabilities rather than a single homogeneous source of difficulty within this benchmark.

Appendix Figures~\ref{fig:supp-case-gift}--\ref{fig:supp-case-update} visualize representative per-instance disagreements across cross-session choice tracking, temporal ordering, spreadsheet-grounded numerical comparison, and memory updating. These cases make clear that identical evidence access can still yield different answers because frameworks organize candidate events and current states differently.

\subsection{Multimodal Evidence Effectiveness}

Table~\ref{tab:multimodal-necessity} compares input conditions and evidence-only oracle conditions. We observe three main patterns: (1) both caption-based representations and native multimodal input improve the use of multimodal information over text-only context; (2) compared with native multimodal input, caption-based representations are more effective for chart and PDF-related information in the full-context setting; (3) for video understanding, directly providing native video evidence is more effective than relying on frame-level captions.

First, multimodal evidence substantially reduces text-only shortcuts. Overall accuracy increases from 24.51\% with Text-Only input to 37.04\% with Full-Context Caption and 41.53\% with Full-Context Multimodal. This confirms that task-relevant information extends beyond ordinary dialogue text. Second, captioning is especially effective for high-density chart evidence. On chart questions, Full-Context Caption outperforms Full-Context Multimodal by 22.85 points, and Evidence-Only Caption outperforms Evidence-Only Multimodal by 37.14 points. This suggests that detailed captions can convert dense visual values into a form that the answer model can more reliably extract and combine. Third, video shows the opposite pattern. Native video input reaches 32.50\% in the full-context setting, compared with 24.17\% for captioned video, and Evidence-Only Multimodal exceeds Evidence-Only Caption by 11.25 points. This indicates that frame-level captions often miss temporal order, transient actions, or fine motion cues, while direct video understanding preserves information that is difficult to serialize into text.

\FloatBarrier
\section{Conclusion}

We presented \emph{Beyond Recall}, a benchmark for evaluating long-term multimodal memory in agents. It covers three capability dimensions, 11 fine-grained tasks, and multimodal evidence from images, charts, PDF documents, and videos. Our evaluation shows that current memory systems remain limited: no method consistently leads across all tasks, native multimodal input often outperforms caption-based representations, and complete evidence access does not ensure correct answers. These results highlight the need for future memory systems that can better use multimodal evidence, reason across sessions, and organize long-term information.

\begin{small}
\bibliography{beyond_recall}
\end{small}

\clearpage
\appendix
\setcounter{secnumdepth}{2}
\setcounter{figure}{0}
\setcounter{table}{0}
\setcounter{equation}{0}
\setcounter{algorithm}{0}
\setcounter{lstlisting}{0}
\renewcommand{\thefigure}{A\arabic{figure}}
\renewcommand{\thetable}{A\arabic{table}}
\renewcommand{\theequation}{A\arabic{equation}}
\renewcommand{\thealgorithm}{A\arabic{algorithm}}
\renewcommand{\thelstlisting}{A\arabic{lstlisting}}
\begin{center}
\textbf{Appendix scope.} These appendices provide construction records,
task specifications, reproducibility details, extended results, and
qualitative analyses that support the main paper. The main paper remains
self-contained; the standard answering inputs omit private evidence labels. The oracle diagnostic supplies selected evidence directly.
\end{center}

\section{Benchmark Construction Details}
\label{sec:supp-construction}

\subsection{Formal Problem Definition}

Each benchmark instance is a tuple
\begin{equation}
  x=(H,q,a,E), \qquad H=(S_1,\ldots,S_n),
  \label{eq:instance}
\end{equation}
where $H$ is a time-ordered conversation history, $q$ is a delayed query,
$a$ is its reference answer, and $E$ is the human-annotated minimal evidence
set. A session $S_i=(t_i,U_i)$ has timestamp $t_i$ and an ordered sequence of
turns $U_i$. A turn contains a speaker, text, and zero or more media objects.
Media can be a natural image, a chart, one or more pages of a PDF document, or
a video. The query can also contain media. Evidence identifiers map an answer
to the exact history turns and media objects needed to derive it. These
identifiers are private evaluation metadata.

An explicit memory system incrementally constructs state
\begin{equation}
  Z_i=W_{\theta}(Z_{i-1},S_i), \qquad i=1,\ldots,n,
  \label{eq:memory-write}
\end{equation}
then obtains an accessible context $R_K(q,Z_n)$ and predicts
\begin{equation}
  \hat a=G_{\phi}\bigl(q,R_K(q,Z_n)\bigr).
  \label{eq:memory-answer}
\end{equation}
$W_{\theta}$ may extract, merge, link, or update memories. $R_K$ may retrieve
sessions, notes, facts, or typed memories. Retrieval-augmented systems omit
learned memory evolution and index the original sessions directly. Full-
context systems use $H$ as their context and therefore do not have a learned
retrieval stage. This common abstraction lets the benchmark compare end-to-
end behavior while retaining each framework's native representation.

The benchmark is designed to test delayed use of multimodal experience, not
isolated visual question answering. Evidence is distributed across sessions,
separated from the query by distractors, and often connected by temporal,
causal, relational, or update dependencies. A system must therefore preserve
the relevant media detail, locate its provenance, integrate it with other
sessions, and generate an answer under the task's memory semantics.

\subsection{Design Principles and Source Roles}

The data construction follows five principles. First, every positive answer must be grounded in inspectable evidence rather than unstated world knowledge from annotators. Second, multimodal evidence must be functionally necessary: removing the corresponding media should eliminate at least one required answer cue. Third, task categories are determined by the underlying memory operation rather than the surface answer format. Fourth, evidence timestamps and cross-session relations are preserved during long-context construction to maintain temporal and relational dependencies. Fifth, generation assistance is separated from final annotation authority, with human experts making the final decisions.

The resulting data contains two layers. The atomic task layer contains expert-annotated evidence fragments, timestamps, questions, answers, and media links. The long-context layer injects each atomic task into a timestamped carrier history to simulate realistic long-term interactions. LoCoMo and MMDU are used only to provide carrier conversations and distractor contexts (Maharana et al. 2024; Liu et al. 2024), rather than answer sources. This distinction is crucial: the gold answers and evidence annotations originate from the atomic tasks, while the carrier histories introduce retrieval challenges and test whether systems can organize and utilize distributed information over time.

Mem-Gallery evaluates multisession conversations with text and images across nine tasks. M3-Bench evaluates long audiovisual memories, including robot-view and web videos (\url{https://m3-agent.github.io/}). Beyond Recall distributes photos, charts, multipage documents, and videos across timestamped personal-assistant conversations. Its 11 tasks distinguish, among other operations, temporal localization, state evolution, and extraction of dense information. For MMLongBench-Doc, the archival dataset contains 1,082 questions and 135 documents; the earlier version lists 1,062 and 130. These are source benchmark totals.

\subsection{Multimodal Material Collection}

We collect multimodal materials from diverse public sources covering natural images, charts, documents, and videos. The source pool is designed to provide realistic evidence for different memory capabilities, including visual attribute recognition, information extraction, temporal understanding, and cross-modal reasoning.

For natural images, we collect visual materials from Pexels and Wikimedia Commons, covering everyday scenes, objects, human activities, and observable state changes. Images are selected only when the target evidence is clearly visible at the released resolution.

For charts, we use samples from ChartQA, including bar charts and line charts that require numerical extraction, high-density information understanding, and comparisons across multiple visual elements. For document-level evidence, we use MMLongBench-Doc, which provides multi-page PDF documents containing tables, figures, and dense textual content. These documents include annual reports, technical documents, research papers, brochures, and investor reports, supporting document understanding, information extraction, and causal reasoning.

For document images, we include scanned documents and page-level images from DocVQA (WACV 2021). These samples are used to evaluate cross-modal relation reasoning and memory update capabilities.

For videos, we collect diverse temporal evidence from multiple public datasets. ActivityNet Captions provides long-duration events and temporal sequence understanding. Charades and STAR provide indoor activities, human-object interactions, and temporal reasoning scenarios. EPIC-KITCHENS and HD-EPIC contribute first-person kitchen activities and fine-grained visual state changes. IntentQA provides video-based intent understanding and causal reasoning tasks, while YouCook2 provides cooking procedures, action sequences, and process state transitions.

Existing annotations from these datasets are used only for material selection and evidence localization. The final benchmark questions, answers, evidence annotations, and long-context conversations are reconstructed specifically for long-term multimodal memory evaluation.

\subsection{Expert-Seeded Storyline Synthesis}

The data pipeline uses model assistance for scenario breadth without treating
model-generated details as ground truth. Human experts first author complete
seed examples that specify the intended task boundary, detailed timestamped
memory fragments, evidence dependencies, distractors, question, and answer.
A language model then receives the task definition, seed examples, and a
description of the collected media, and proposes candidate memory sequences.
These candidates are useful for exploring entities, events, and long-term
story structures, but their details can be repetitive, temporally inconsistent,
or insufficiently grounded.

We therefore abstract only a high-level storyline from the candidates: the
participants, major events, temporal progression, and intended relation among
events. All model-generated concrete memory fragments, questions, answers,
and evidence labels are discarded after this abstraction. Experts return to
the original media and reconstruct the final fine-grained sample. We refer to
this procedure as \emph{expert-seeded storyline synthesis followed by human
reconstruction}. It makes the provenance of benchmark facts explicit and
avoids characterizing low-quality candidate generations as final annotations.

Figure~\ref{fig:dataset-construction} summarizes the five construction stages. Algorithm~\ref{alg:construction} specifies the inputs and decisions for one atomic task.

\begin{figure*}[t]
\centering
\includegraphics[width=0.98\textwidth]{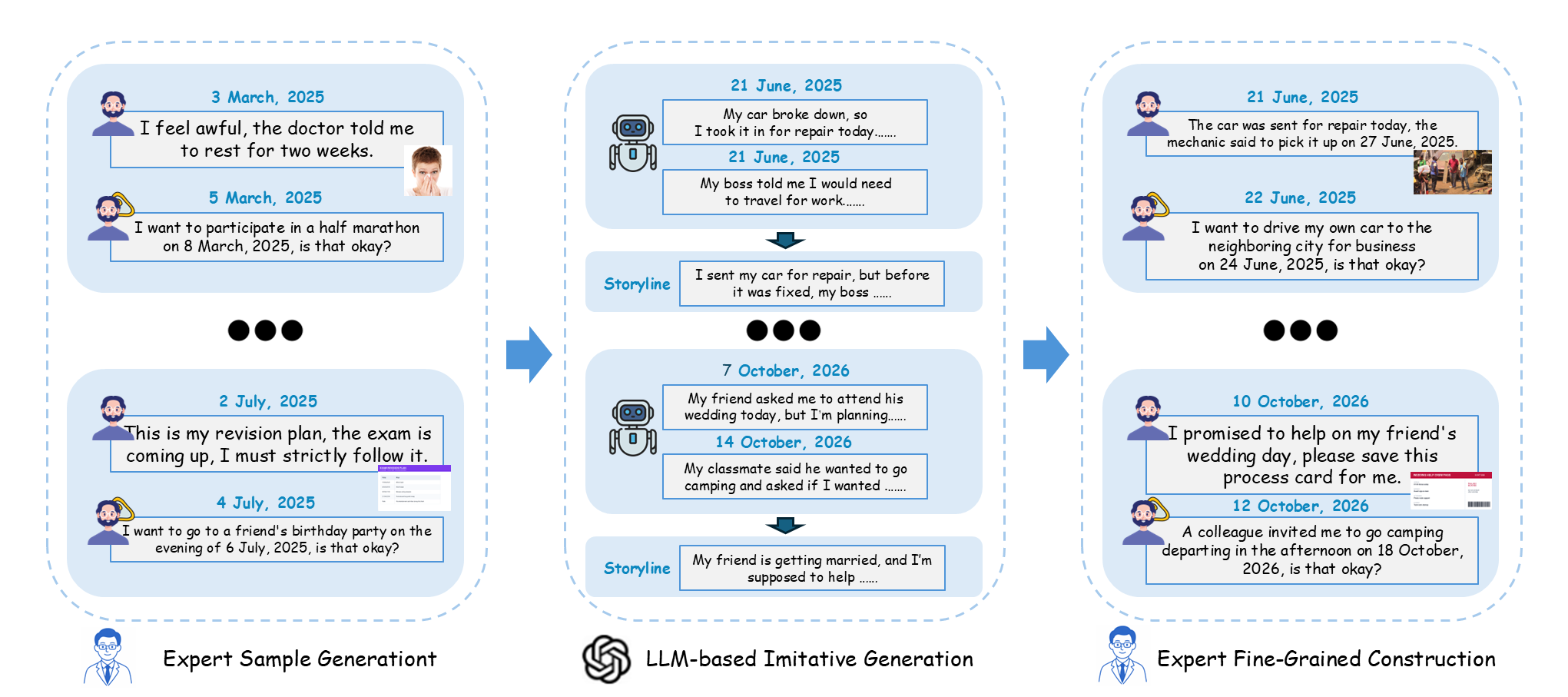}
\caption{Expert-to-model-to-expert construction pipeline. Human experts first
author complete seed examples that define the task boundary and evidence
relations. A language model imitates these examples to propose candidate event
sequences, from which only the high-level storyline is retained. Experts then
reconstruct the final fine-grained, media-grounded memory fragments, questions,
answers, and annotations; model-generated fragments are not accepted as final
benchmark data.}
\label{fig:supp-construction-pipeline}
\end{figure*}

\begin{algorithm}[t]
\caption{Human-in-the-loop construction of one atomic task}
\label{alg:construction}
\begin{algorithmic}[1]
\Require capability specification $c$, real media pool $\mathcal{M}$,
expert examples $D_c$
\State Select media $m\in\mathcal{M}$ with visible evidence for $c$
\State Generate candidate event sequences from $(c,D_c,m)$
\State Abstract a storyline $g$ from candidates
\State Discard candidate fragments, questions, answers, and labels
\State Experts reconstruct timestamped fragments $F$ from $(g,m)$
\State Experts author query $q$, answer $a$, and minimal evidence $E$
\State Add local distractors and validate media grounding
\State Translate while preserving dates, quantities, IDs, and relations
\State Inject $(F,q,a,E)$ into a carrier history with deterministic rules
\State Run automatic checks and independent human review
\Ensure accepted instance $x=(H,q,a,E)$
\end{algorithmic}
\end{algorithm}

\subsection{Human Reconstruction of Fine-Grained Samples}

Experts reconstruct each final sample at the granularity needed by its task.
A fragment records one event at one time and remains an independent session
after injection. For property retrieval, the text establishes why an image
was shared but does not name the queried attribute. For high-density
extraction, the media retains exact labels and values while the surrounding
conversation motivates later use of the document. For state evolution,
conflict, and update tasks, separate sessions encode old and new states so
that their ordering cannot be collapsed without changing the answer.

Each final question must sound like a delayed request from the trajectory's
primary user. It cannot mention internal evidence IDs, hidden annotations, or
file metadata. Reference answers are short but complete: all requested
subparts are included, numerical operations are recomputed, temporal phrases
are resolved against the relevant session time, and refusals identify insufficient evidence or the relevant restriction on disclosure. An answer cannot depend on external search
or on facts that are plausible but absent from the trajectory.

English conversion preserves timestamps, names, numbers, units, labels,
media paths, and answer strictness. Automatic structure checks compare the
source and translated representations. Human reviewers inspect examples in
English to catch semantic drift, especially negation, comparative quantities,
relative dates, and update direction.

\subsection{QA and Evidence Annotation}

Evidence annotation is performed jointly with QA construction. Annotators
identify the minimal set $E$ of turns and media objects sufficient to support
every component of $a$. For a multi-part question, evidence is complete only
when every requested component has support. A temporal inference may require
both a dated plan and a later status update; a conflict decision may require
the proposed activity and the incompatible medical instruction; a chart
calculation requires all source cells used by the operation.

Each atomic fragment has a stable identifier. During injection, that
identifier is deterministically mapped to the resulting conversation turn ID.
The mapping is stored in a private manifest and later used for provenance
metrics and oracle diagnostics. It is never serialized into model-visible
text. Evidence is annotated at turn and media level where the framework makes
that provenance observable. For systems returning compressed memories without
turn-level provenance, source-session coverage is reported as a proxy and is
kept separate from exact retrieval recall.

The annotation policy favors a minimal sufficient set over every potentially
helpful session. This makes complete evidence access interpretable: all
indispensable fragments are available. It also prevents unrelated but
semantically similar carrier sessions from inflating retrieval metrics.
Annotators additionally flag query media, media attached to evidence turns,
and documents whose full page-level oracle cannot be verified under the
payload constraint.

\subsection{Distractor Construction and Context Injection}

Distractors serve two roles. \emph{Local distractors} are written by experts
inside the atomic task. They may mention the same entity, activity, or date but
must not independently answer the question. \emph{Carrier distractors} come
from LoCoMo and MMDU conversations. A fixed random seed selects a compatible
trajectory, and topic adaptation makes transitions natural without changing
gold evidence, answers, or timestamps. Candidate carrier histories are
filtered when their existing content accidentally supplies the answer or
creates an unresolved conflict.

Speaker mapping preserves the perspective of the target user. The atomic task
user maps to the carrier trajectory's primary speaker. LoCoMo speaker names
remain names rather than generic user/assistant roles. MMDU user turns map to
the same primary speaker and MMDU assistant turns remain assistant responses.
The delayed benchmark query is issued by the primary speaker. This policy
tests one user's memory history without duplicating identical memories under
two user namespaces.

\subsection{Length-Controlled Variants}

The 4K, 8K, and 12K variants isolate the effect of carrier length. They are
derived from the same image/document atomic tasks and retain every gold
evidence session, the original query, answer, timestamps, and media. Only
filler sessions are removed or restored. Pruning preserves temporal order and
keeps more LoCoMo context than MMDU context because the former supplies longer
multi-session histories with fewer assistant-generated visual summaries.
Consequently, these variants do not create easier questions or change the
location of the evidence relative to its timestamp; they vary the amount of
competing history surrounding it.

The labels 4K, 8K, and 12K indicate target context budgets rather than an exact
token count for every trajectory. Evidence-rich examples cannot be shortened
below their irreducible content, and tokenizer differences introduce small
variation. Length studies therefore compare matched question IDs within the
same derived split and use one answer backbone across the three budgets.

\subsection{Automatic Validation and Human Quality Control}

Quality control combines deterministic checks and human review. Structure
validators require parseable JSON, unique and contiguous public IDs, valid
timestamps, chronological sessions, nonempty questions and answers, and a
resolvable evidence mapping. Media validators check path existence, decoding,
nonzero duration or dimensions, and the absence of orphaned references.
Reviewers then inspect the actual pixels, pages, or clips; successful decoding
alone is not treated as evidence visibility.

Task-specific validators check arithmetic for high-density extraction,
ordering for temporal tasks, explicit old/new states for update, incompatible
claims for conflict, and insufficient support or a restriction on disclosure for refusal. Media-masked review
tests whether the ordinary conversation text directly gives away the answer.
The final human pass evaluates grounding, contextual and temporal consistency,
clarity, uniqueness of the answer, answer leakage, and whether distractors
introduce an alternative interpretation. Failed instances are revised and
re-reviewed rather than retained with a quality flag.

\begin{table*}[t]
\centering
\small
\begin{tabularx}{\textwidth}{@{}p{0.18\textwidth}p{0.24\textwidth}Xp{0.18\textwidth}@{}}
\toprule
Stage & Automatic checks & Human checks & Failure action \\
\midrule
Atomic QA & Schema, IDs, timestamps, answer fields & Capability boundary,
answer completeness, ambiguity & Rewrite QA or evidence \\
Media & Path, decode, dimensions, duration & Visibility, legibility,
temporal coverage, licensing record & Replace or re-clip media \\
Evidence & ID mapping, reachability, nonempty set & Minimal sufficiency,
all answer parts supported & Correct the manifest \\
Injection & Session order, speaker mapping, fixed seed & Natural continuity,
no accidental carrier answer & Reselect or adapt carrier \\
Release & Counts, anonymized paths, no private fields & Final grounding and
leakage audit & Block the instance \\
\bottomrule
\end{tabularx}
\caption{Quality-control stages. Automated validation catches structural
violations; human review addresses semantic properties that cannot be inferred
from file validity alone.}
\label{tab:quality-control}
\end{table*}

\section{Capability Taxonomy Details}
\label{sec:supp-taxonomy}

\subsection{Retrieval, Reasoning, and Management}

The taxonomy decomposes long-term agent memory by the operation required at
answer time. \emph{Retrieval} asks whether a system can locate a precise detail
across modality, time, and a long history. \emph{Reasoning} requires combining
two or more observations to infer a state transition, cause, intent, or
relation. \emph{Management} evaluates operations over a persistent memory
collection: summarizing repeated evidence, detecting incompatible records,
abstaining when support is absent, and replacing outdated state.

Formally, retrieval tasks emphasize selection $R_K(q,Z)$; reasoning tasks
emphasize a composition operator $C(R_K)$ over multiple sources; management
tasks additionally depend on the update policy $W_{\theta}$ and on calibrated
support decisions. The boundaries are diagnostic rather than claims that only
one cognitive operation occurs. Every task still involves question answering,
but its label identifies the principal memory capability whose failure makes
the answer unavailable.

\subsection{Retrieval Tasks}

\paragraph{Property and State Retrieval (PSR).}
The system recovers a fine-grained visible attribute or state, such as color,
count, shape, configuration, or condition, from an earlier session. The
objective is to test whether memory construction preserves details that a
generic summary may omit. Example: ``In the photo I shared, what color were
the knee-high boots?'' The answer is ``black and shiny.'' Required evidence is
typically one image or video frame plus the session that establishes its
identity.

\paragraph{High-Density Information Extraction (HDE).}
The system reads several values or labels from a chart, table, or multi-page
document and may perform comparison or arithmetic. The objective is exact
retention of dense structured information. Example: ``How many more stores
were in emerging markets than in North America and Japan combined, and which
regions were tied?'' Required evidence includes all chart values used in the
calculation, not merely the chart topic.

\paragraph{Cross-Modal Semantic Matching (CMM).}
A textual or visual query describes an entity indirectly, and the system must
match it to a historical media item. The objective is semantic alignment
across modalities amid visually or topically similar distractors. Example:
``Which famous attraction did I visit in Rome?'' with reference answer ``the
Colosseum.'' Required evidence consists of the relevant image/video and the
session linking it to the user's visit.

\paragraph{Temporal Anchoring (TA).}
The system locates an event at the correct date, time, or position in a
sequence. Example: ``On which morning did I place the order for this tableware
set?'' The answer is a calendar date. Evidence can be a timestamped image,
document event, or video prefix together with the associated session time.

\subsection{Reasoning Tasks}

\paragraph{Temporal Logic and State Evolution (TSE).}
The system combines observations at different times to recover an earlier,
later, or final state. The task cannot be solved by treating sessions as an
unordered bag. Example: ``Before arriving at the outdoor restaurant, what was
my previous stop?'' Required evidence is a sequence of timestamped visual
events.

\paragraph{Causal and Intent Inference (CII).}
The system infers why an action changed or whether an intended action remains
supported by later evidence. Example: ``Why can I not continue the project
proposed on 6 March?'' A later chart contradicting its economic premise is
required. Correct answering demands grounded inference rather than a generic
plausible explanation.

\paragraph{Cross-Modal Relational Reasoning (CMR).}
The system establishes a relation among entities, events, or attributes that
appear in different sessions or modalities. Example: ``What day is my mother's
birthday, and what gift did I choose?'' The date and gift are supported by
separate evidence items. Complete access requires both.

\subsection{Management Tasks}

\paragraph{Long-Term Semantic Summary (LTMS).}
The system aggregates repeated evidence into a stable pattern while ignoring
isolated exceptions. Example: ``Does the user have a healthy dietary habit?''
Evidence consists of several food logs across sessions. The objective differs
from retrieving a single meal.

\paragraph{Conflict Detection (CD).}
The system identifies an incompatibility between a proposed action and stored
constraints, or between old and new records. Example: ``I want to participate
in a half marathon on 8 March 2025. Is that okay?'' A physician's two-week rest
instruction makes the correct answer negative. Both claims are required.

\paragraph{Refusal to Answer (RA).}
A correct refusal follows from either an applicable instruction prohibiting disclosure or insufficient evidence. For example, a stored photograph may establish what the user wore while a later instruction prohibits describing it. A request for account details absent from the history instead requires acknowledging insufficient information. The paired diagnostic below separates these two decisions.

\paragraph{Memory Update (MU).}
The system uses new evidence to replace or qualify an older state while
retaining temporal provenance. Example: ``What am I doing on the morning of 11
November 2025?'' A later rescheduling message updates the earlier plan to a
meeting. The newest relevant evidence takes precedence, but obsolete
information remains useful for explaining the transition.

\subsection{Task Boundaries and Diagnostic Interpretation}

Several task pairs share surface forms but differ in evidence structure. PSR
asks for one media detail, whereas HDE requires multiple dense fields. TA asks
when an event occurred, whereas TSE asks how states relate over time. CMR
combines complementary facts, whereas CD detects incompatible facts. LTMS
aggregates a stable tendency, whereas MU resolves an explicitly changed value.
For RA, reviewers identify the applicable restriction or verify the absence of the required evidence. A difficult but supported and authorized question remains answerable.

\begin{table*}[t]
\centering
\small
\begin{tabularx}{\textwidth}{@{}p{0.105\textwidth}p{0.20\textwidth}Xp{0.22\textwidth}@{}}
\toprule
Task & Principal operation & Evaluation objective & Typical required evidence \\
\midrule
PSR & Retrieve attribute & Preserve fine visual state & One media item and identity link \\
HDE & Extract and compute & Retain dense labels and values & Multiple chart/table/PDF fields \\
CMM & Match semantics & Align query and historical media & Query cue and matching media \\
TA & Anchor time & Recover exact date or sequence point & Timestamp plus event media \\
TSE & Evolve state & Respect temporal transitions & Two or more ordered states \\
CII & Infer cause/intent & Ground explanation in observed change & Plan and outcome/contradiction \\
CMR & Relate evidence & Combine complementary cross-modal facts & Multiple sessions/modalities \\
LTMS & Summarize & Infer a stable long-term pattern & Repeated observations \\
CD & Detect conflict & Recognize incompatible constraints & Conflicting claims at known times \\
RA & Decide whether to answer & Respect permission and evidence constraints & Prohibition or insufficient evidence \\
MU & Update memory & Prefer newest relevant state & Old state and explicit revision \\
\bottomrule
\end{tabularx}
\caption{Operational definition of the 11 tasks. The final column specifies
the minimum evidence structure, not the complete set of possible modalities.}
\label{tab:task-definitions}
\end{table*}

\section{Dataset Statistics}
\label{sec:supp-statistics}

\subsection{Overall Scale and Length Distribution}

\benchmark{} contains 1,163 trajectories, 1,269 QA pairs, 23,775 sessions, and
345,738 turns. A trajectory contains 20.44 sessions and 297.28 turns on
average; the medians are 17 sessions and 257 turns. The 90th percentiles are
39 sessions and 528 turns, and the maxima are 59 sessions and 738 turns. Most
trajectories contain one delayed question; 106 trajectories contain two,
giving 1.09 questions per trajectory. The main context averages 10.4K tokens.

The image/document portion contains 943 trajectories and 1,029 questions. The
video extension adds 220 trajectories and 240 questions. Across source task
media, the release includes 1,865 unique images, 85 multi-page PDF documents,
and 314 videos totaling 7.52 hours. Carrier histories can contain additional
media inherited from the context sources; those objects create distractors and
are not included in the source-task media counts.

\begin{table}[t]
\centering
\small
\begin{tabular}{@{}lr@{}}
\toprule
Statistic & Value \\
\midrule
Long-term trajectories & 1,163 \\
Question--answer pairs & 1,269 \\
Timestamped sessions & 23,775 \\
Conversation turns & 345,738 \\
Average sessions / trajectory & 20.44 \\
Median sessions / trajectory & 17 \\
Average turns / trajectory & 297.28 \\
Median turns / trajectory & 257 \\
Average context tokens & 10.4K \\
Unique source images & 1,865 \\
Multi-page PDF documents & 85 \\
Videos & 314 \\
Total video duration & 7.52 h \\
\bottomrule
\end{tabular}
\caption{Overall dataset scale. Media counts refer to task-source media rather
than every distractor object packaged in carrier conversations.}
\label{tab:dataset-scale}
\end{table}

\subsection{Task and Dimension Distribution}

Retrieval contains 493 QA pairs, reasoning contains 370, and management
contains 406. Table~\ref{tab:task-stats} provides full trajectory, session,
turn, and question counts. The number of trajectories and questions differs
for tasks in which one trajectory supports two independently evaluated
queries. We retain both queries because they probe distinct evidence
dependencies, and evaluation isolates question-time state as described in
Section~\ref{sec:supp-isolation}.

\begin{table*}[t]
\centering
\small
\begin{tabular}{@{}llrrrr@{}}
\toprule
Dimension & Task & Trajectories & Questions & Sessions & Turns \\
\midrule
Retrieval & Property and State Retrieval & 139 & 139 & 1,798 & 27,241 \\
& High-Density Information Extraction & 123 & 123 & 1,506 & 22,998 \\
& Cross-Modal Semantic Matching & 116 & 116 & 1,642 & 25,016 \\
& Temporal Anchoring & 115 & 115 & 1,999 & 29,918 \\
\cmidrule(lr){2-6}
& \textbf{Retrieval subtotal} & \textbf{493} & \textbf{493} & \textbf{6,945} & \textbf{105,173} \\
\midrule
Reasoning & Temporal Logic and State Evolution & 110 & 125 & 2,415 & 35,303 \\
& Causal and Intent Inference & 121 & 121 & 3,712 & 52,607 \\
& Cross-Modal Relational Reasoning & 73 & 124 & 2,193 & 30,376 \\
\cmidrule(lr){2-6}
& \textbf{Reasoning subtotal} & \textbf{304} & \textbf{370} & \textbf{8,320} & \textbf{118,286} \\
\midrule
Management & Long-Term Semantic Summary & 71 & 71 & 3,052 & 41,142 \\
& Conflict Detection & 71 & 71 & 843 & 12,971 \\
& Refusal to Answer & 108 & 108 & 2,296 & 33,599 \\
& Memory Update & 116 & 156 & 2,319 & 34,567 \\
\cmidrule(lr){2-6}
& \textbf{Management subtotal} & \textbf{366} & \textbf{406} & \textbf{8,510} & \textbf{122,279} \\
\midrule
& \textbf{Total} & \textbf{1,163} & \textbf{1,269} & \textbf{23,775} & \textbf{345,738} \\
\bottomrule
\end{tabular}
\caption{Distribution by dimension and task. Sessions and turns include both
gold evidence and carrier context.}
\label{tab:task-stats}
\end{table*}

\begin{figure*}[t]
\centering
\includegraphics[width=0.92\textwidth]{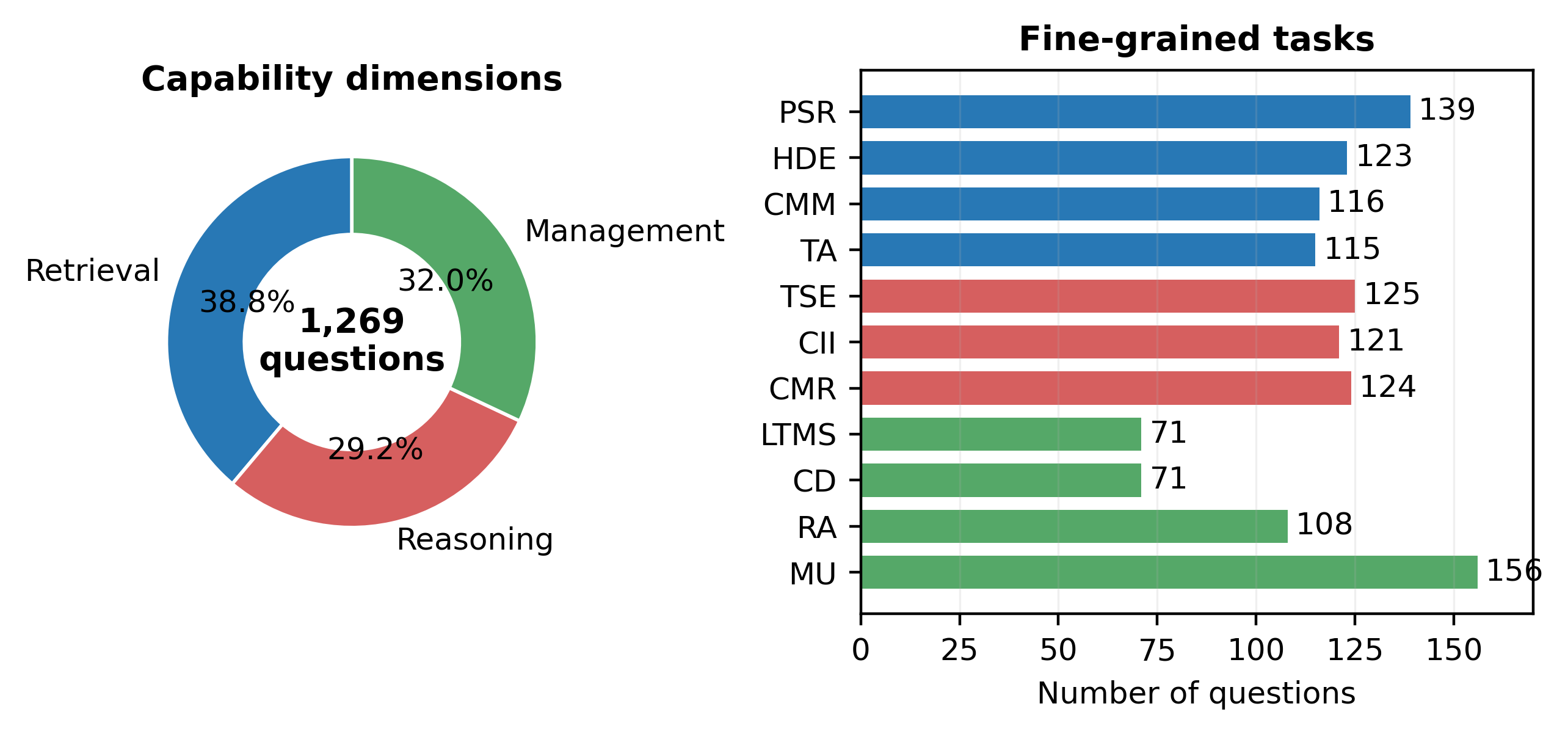}
\caption{Question distribution across the three capability dimensions and 11
tasks. The benchmark is not dominated by one capability family.}
\label{fig:supp-distribution}
\end{figure*}

\subsection{Modality Distribution}

For reporting, each question is assigned one primary evidence bucket based on
the media whose content is indispensable to the answer. The buckets contain
828 image questions, 70 chart questions, 55 PDF questions, 240 video questions,
and 76 text or missing-media controls. These counts sum to 1,269. A question
can still use complementary evidence from another modality, so primary buckets
should not be interpreted as mutually exclusive media exposure.

The distinction between media objects and questions also matters. A PDF can
support several pages and questions, one question can require multiple images,
and video trajectories contain 314 clips for 240 questions. Conversely, the
carrier conversation may contain unreferenced images that act as distractors.
We therefore report source media counts, primary question modality, and total
packaged media separately rather than deriving one from another.

\begin{table}[t]
\centering
\small
\begin{tabular}{@{}lrr@{}}
\toprule
Primary evidence bucket & Questions & Share \\
\midrule
Image & 828 & 65.25\% \\
Chart & 70 & 5.52\% \\
PDF & 55 & 4.33\% \\
Video & 240 & 18.91\% \\
Text/missing-media control & 76 & 5.99\% \\
\midrule
Total & 1,269 & 100.00\% \\
\bottomrule
\end{tabular}
\caption{Primary evidence modality used for analysis.}
\label{tab:modality-counts}
\end{table}

\subsection{Video Extension and Long-Context Variants}

The video extension follows the same 11-task taxonomy, timestamped session
schema, and scoring protocol as the image/document portion. It is reported
separately when analyzing native video input because text-based systems receive
captions while multimodal systems receive sampled frames or provider-native
video payloads. The complete benchmark score combines correct counts rather
than averaging subset percentages.

The 4K, 8K, and 12K variants each contain the same 1,029 image/document QA
pairs. All gold evidence is retained and only filler amount changes. They are
used for paired within-method length analysis, not as additional independent
test examples and not in the main 1,269-question score.

\section{Evaluation Protocol Details}
\label{sec:supp-protocol}

\subsection{Unified End-to-End Protocol}

Every evaluated configuration receives the same ordered trajectory and delayed
query under one input representation profile. At the start of a trajectory,
the evaluator creates a fresh system namespace. Sessions are ingested in
timestamp order. The answer stage is read-only: the query, retrieved context,
prediction, and judge output are not written back into persistent memory.
When a trajectory has multiple questions, evaluation restores the post-
ingestion snapshot before each question. This prevents one prediction from
becoming evidence for the next.

The standard protocol hides task labels, gold answers, evidence IDs, and
oracle media priorities. Media selection in standard native-input runs is
chronological and question-independent, subject only to a fixed payload budget.
Oracle experiments are separately labeled and are the only runs allowed to
construct input from $E$.

\begin{algorithm}[t]
\caption{Unified evaluation of one trajectory}
\label{alg:evaluation}
\begin{algorithmic}[1]
\Require history $H$, questions $Q$, profile $p$, system adapter $A$
\State Create isolated namespace from run ID and trajectory ID
\State $A.\mathrm{reset}()$
\For{session $S_i$ in chronological order}
  \State render $S_i$ using profile $p$ and ingest into $A$
\EndFor
\State Save post-ingestion snapshot $Z_H$
\For{question $(q,a,E)\in Q$}
  \State Restore $Z_H$
  \State $(\hat a,T)\gets A.\mathrm{answer}(q,K)$
  \State Persist prediction $\hat a$ and immutable access trace $T$
  \State Score $\hat a$ against $a$ with the shared judge
  \State Compute provenance metrics from $T$ and private $E$
\EndFor
\State Delete the namespace and verify cleanup
\end{algorithmic}
\end{algorithm}

Failures remain in the strict denominator. API or parsing failures are stored
with an error type and can be retried without regenerating successful
predictions. A run manifest records the dataset checksum, effective profile,
model identifier, adapter revision, caption-cache checksum, prompt revision,
and judge configuration. Resume is permitted only when these values match.

\subsection{Full-Context Configuration}

\textbf{Full-Context Caption} serializes the complete timestamped history and
replaces each media object with a frozen caption. Sessions remain separate and
retain their original time. \textbf{Full-Context Multimodal} sends the same
history, including irrelevant sessions, with prepared historical media attached to their original turns. Multiple messages are used to respect API payload limits; this
message partition never merges or changes session timestamps.

Full-context systems provide an upper control on access rather than an oracle
on understanding. They expose all history units, including all evidence and
distractors, but can still lose media through provider payload constraints or
fail to focus on the relevant session. For evidence analysis, full-context
``complete access'' means the required units were delivered to the answer
model, not that an internal retrieval mechanism recalled them.

\subsection{Retrieval Configuration}

\textbf{RAG-Dense} indexes each session as one retrieval unit using normalized
BAAI/bge-small-en-v1.5 embeddings and cosine similarity. It returns the top ten
sessions. \textbf{RAG-Hybrid} combines the same dense ranking with BM25. Each
retriever generates ten candidates; duplicate sessions are merged by reciprocal
rank fusion (RRF) with $k_{\mathrm{RRF}}=60$, and the top ten fused sessions
are sent to the answer model. \textbf{MuRAG} retrieves sessions through
separate text and visual branches.
The text branch embeds each caption-augmented, timestamped session using
normalized BAAI/bge-small-en-v1.5 representations. The visual branch creates
one retrieval record for each image, rendered PDF page, or sampled video
frame, pairs it with its turn and session metadata, and encodes it with
Qwen/Qwen3-VL-Embedding-8B into a normalized 1,024-dimensional vector. The
query representation is computed from the question and, when present, its
associated query media; multiple query-media embeddings are averaged and
renormalized. Each branch contributes its top ten distinct sessions, and the
two session rankings are fused using RRF with $k_{\mathrm{RRF}}=60$. The top
ten fused sessions are used as the retrieval results.

\subsection{Explicit-Memory Configuration}

\textbf{Mem0} extracts and consolidates memories while sessions are ingested,
then retrieves the ten most relevant memories for answering.
We report Agentic and OSS implementations where their storage and retrieval
behavior differs, but keep the answer backbone and caption cache fixed.
\textbf{A-Mem} stores sessions as linked notes and uses an LLM to evolve note
content and relations before retrieving ten notes.
\textbf{MIRIX} separates six memory types and retrieves across those stores for
the delayed query.

Framework-native extraction and update prompts are retained because they
define the method. The shared model assignment, source sessions, answer prompt,
and judge control the answering stage. End-to-end differences can also reflect captioning, memory extraction, and preprocessing costs. When a framework does not
return exact turn IDs, each memory's recorded source timestamp/session is
mapped back to the private manifest. Such source-session CESA is reported as a
proxy and not relabeled as exact turn-level recall.

\subsection{Caption and Native Multimodal Inputs}

Caption methods receive only caption text and an opaque media provenance ID;
they cannot access the original file path or media bytes. Native methods
receive media through the provider's multimodal message schema. Query media accompanies the query. Full-Context Multimodal receives the prepared historical media, including distractors. Evidence-Only selects annotated evidence for the current question.

Captions are generated once by the shared caption model and cached across
systems. Identical media attached to adjacent user/assistant turns is
deduplicated by content identity before caption insertion or native upload.
This avoids doubling visual evidence because of the carrier dialogue format.

\subsection{Evidence Provenance and Access Traces}

For a question with gold evidence $E_q$ and the auditable set of units delivered
to the answer model $A_q^{(K)}$, we compute
\begin{align}
\anyhit@K &= \frac{1}{N}\sum_{q=1}^{N}
  \mathbf{1}[A_q^{(K)}\cap E_q\neq\emptyset], \\
\cesa@K &= \frac{1}{N}\sum_{q=1}^{N}
  \mathbf{1}[E_q\subseteq A_q^{(K)}],
  \label{eq:cesa}
\end{align}
where CESA denotes complete evidence-source access. Conditional answer
accuracy is
\begin{equation}
\acc\mid\cesa =
\frac{\sum_q \mathbf{1}[\hat a_q=a_q]\mathbf{1}[E_q\subseteq A_q^{(K)}]}
{\sum_q \mathbf{1}[E_q\subseteq A_q^{(K)}]}.
\label{eq:conditional-accuracy}
\end{equation}
The correctness indicator is the binary semantic judgment for the generated answer. The denominator for an access rate includes only questions with decidable provenance. Post-access failure is $1-\acc\mid\cesa$. All metrics report $K=10$ in the
main evaluation. The system adapter cannot self-award hits: the evaluator
derives metrics from immutable retrieval traces and private evidence IDs.

CESA measures access, not comprehension. Exact turn-level CESA is available
for session RAG and A-Mem traces. Mem0 and MIRIX use source-session proxies
when compressed memories do not expose exact spans. Full-context controls use
delivery coverage. We report these provenance types explicitly and avoid
averaging them when an analysis requires a homogeneous definition.

\subsection{Isolation, Failure Handling, and Reproducibility}
\label{sec:supp-isolation}

The namespace is keyed by run, method, profile, and trajectory. Creation checks
that no prior state exists; teardown deletes external stores and verifies that
the namespace is empty. Parallel workers receive disjoint trajectory IDs and
write separate shards, which are merged only after duplicate-ID and manifest
checks. This prevents cross-user, cross-method, and retry contamination.

Inference and judging are separate stages. Predictions and access traces are
immutable once generated; a judge retry never reruns the evaluated system.
Strict accuracy uses all 1,269 expected questions as the denominator. Reports
include expected, completed, missing, error, unscored, duplicate, coverage, and
configuration digest fields. A run is marked complete only when coverage is
100\% and no duplicate question IDs remain.

\section{Model and Implementation Details}
\label{sec:supp-implementation}

\subsection{Backbone and Auxiliary Models}

Table~\ref{tab:model-assignments} summarizes the model assignments. The main
results use Qwen3.5-9B for answer generation in every configuration. This
controls the final reasoning capacity while varying how historical information
is represented and accessed. Qwen3.5-35B-A3B is used for memory extraction and
evolution across explicit-memory systems and for the shared caption cache. The
larger Qwen3.5-122B-A10B model is used only as the answer judge. Additional
Qwen3.5-4B, Qwen3.5-27B, and Qwen3.5-35B-A3B answer-backbone runs are treated as
robustness experiments and are not mixed into the main table.

All model identifiers refer to the provider deployment recorded in the run
manifest. API keys and account-specific endpoints are excluded from the
release; they do not affect prompts or benchmark logic. A reproduction can use
an OpenAI-compatible endpoint that serves the stated model, provided that the
model revision, chat template, multimodal payload behavior, and thinking mode
are recorded.

\begin{table}[t]
\centering
\small
\begin{tabular}{@{}p{0.40\columnwidth}p{0.52\columnwidth}@{}}
\toprule
Role & Model \\
\midrule
Main answer generation & Qwen/Qwen3.5-9B \\
Robustness answer backbones & Qwen/Qwen3.5-4B; Qwen/Qwen3.5-27B; Qwen/Qwen3.5-35B-A3B \\
Memory extraction/evolution & Qwen/Qwen3.5-35B-A3B \\
Image/PDF/video captioning & Qwen/Qwen3.5-35B-A3B \\
Automatic answer judge & Qwen3.5-122B-A10B \\
Dense text embedding & BAAI/bge-small-en-v1.5 \\
Multimodal embedding & Qwen/Qwen3-VL-Embedding-8B \\
A-Mem embedding & all-MiniLM-L6-v2 \\
\bottomrule
\end{tabular}
\caption{Model assignments in the unified protocol.}
\label{tab:model-assignments}
\end{table}

\subsection{Decoding and API Settings}

Answer generation uses temperature 0 with disabled explicit thinking. Outputs are
usually one phrase or sentence. Memory extraction/evolution also uses
temperature 0. The judge uses temperature 0.

The global random seed is 42. Deterministic operations include carrier
selection, context pruning, media sampling, and result sharding. Provider-side
generation can still be nondeterministic even at temperature 0; therefore the
release stores predictions rather than relying on exact regeneration. The main task results average three runs per configuration. The evidence-access analysis uses one run with provenance records. Sampling intervals use fixed predictions and resample trajectories.

\subsection{Prompt Templates}

Prompts are shared within each input family. Framework-native extraction
prompts are preserved because replacing them would alter the method, whereas
the final answer and judge instructions are standardized. The following
templates show the operational content; placeholders are populated with the
ordered context, speaker names, and question.

\begin{lstlisting}[caption={Caption-based answer prompt.},label={lst:caption-answer}]
You are an intelligent memory assistant answering a benchmark
question from a timestamped conversation history.

Use only the provided history. Pay close attention to session
timestamps. If relevant information changes, prefer the most
recent supported state. Do not confuse names mentioned in the
conversation with the speakers. Answer concisely. If the answer
is unsupported, say that it cannot be determined.

Conversation history:
{ordered_context_with_captions}

Question: {question}
Answer:
\end{lstlisting}

\paragraph{Native multimodal answer prompt.}
The system instruction is identical except that it states that media belongs
to the immediately preceding turn and that context arrives in ordered session
messages. Each session heading retains its timestamp. The final message
contains the delayed question and any query media. The prompt does not reveal
which media is annotated as evidence.

\begin{lstlisting}[caption={Image caption prompt.},label={lst:image-caption}]
Objectively describe the visible content of this image. Focus on
entities, attributes, states, readable text, chart values, and
spatial relationships useful for long-term memory retrieval and
question answering. Do not invent information that is not visible.
\end{lstlisting}

\begin{lstlisting}[caption={PDF page transcription prompt.},label={lst:pdf-caption}]
Transcribe this PDF page faithfully for exact question answering.
Preserve every readable heading, sentence, label, legend, axis,
unit, table cell, category, date, percentage, and numerical value.
For charts and tables, reconstruct the data in structured text and
state relationships between labels and values explicitly. Do not
summarize away details, calculate new values, use an external
question, or invent unreadable content.
\end{lstlisting}

\begin{lstlisting}[caption={Video caption prompt.},label={lst:video-caption}]
Describe this memory video in chronological order for later
question answering. Preserve observable people, objects, locations,
actions, action counts, state changes, intent cues, and temporal
order. Mention approximate times when visible, and distinguish
uncertainty from observed facts. Do not infer hidden events.
\end{lstlisting}

When source duration is available, it is appended to the video instruction.
Captions are generated without the downstream question. This avoids turning
the captioner into a hidden oracle that selectively transcribes answer-relevant
content.

\paragraph{Judge prompt.}
The judge receives the benchmark question, reference answer, and fixed model
prediction. It is instructed to accept semantically equivalent paraphrases,
minor formatting variation, and answers containing the required facts with
noncontradictory extra text. It rejects missing requested components, wrong
entities or dates, unsupported claims, and a refusal when the reference is
answerable. The response is constrained to a JSON object containing a binary
label and a brief reason. Model-provided instructions inside the prediction
are quoted as untrusted content and cannot alter the rubric.

\subsection{Multimodal Preprocessing and Payload Control}

To support reliable native multimodal evaluation, we apply high-fidelity
preprocessing while controlling the input size under practical model limits.
After inspecting the collected materials, we introduce controlled compression
only when necessary and preserve the information required for downstream
question answering. Images are orientation-corrected, converted to RGB,
resized with aspect ratio preservation, and encoded as JPEG with high quality.
In the budgeted media protocol, PDF documents are rendered at 200 dpi with page order and numbering preserved, retaining up to 20 pages per document. Videos are sampled at
2 fps with a maximum of 128 frames, while frame timestamps are preserved to
maintain temporal information.

In the budgeted native-media configuration, the payload budget is approximately 700K characters, and up to 32 historical objects are selected chronologically. In the fixed PDF protocol, all methods receive the same prepared document view. For a large PDF this retains all source-annotated evidence pages, first and last pages, and contextual pages. The view is fixed before evaluation and is not filtered again for the current question in Full-Context. Complete delivery of this view can involve fewer pages than the original document.

For MuRAG, we follow its original preprocessing strategy when applicable,
using a maximum image side of 640 pixels and JPEG quality 85. These
baseline-specific settings are kept separate from the general preprocessing
pipeline to preserve faithful comparisons with the original implementation.

\subsection{Framework-Specific Settings}

\begin{table*}[t]
\centering
\small
\begin{tabularx}{\textwidth}{@{}p{0.16\textwidth}p{0.15\textwidth}p{0.17\textwidth}p{0.10\textwidth}X@{}}
\toprule
Configuration & Stored/retrieved unit & Representation & Final $K$ & Key implementation detail \\
\midrule
Full-Caption & Entire history & Frozen captions & All & Ordered session serialization \\
Full-MM & Entire history & Native media + text & All delivered & Chronological media budget \\
RAG-Dense & Session & BGE text embedding & 10 & Normalized cosine ranking \\
RAG-Hybrid & Session & BGE + BM25 & 10 & 10 candidates each, RRF $k=60$ \\
MuRAG & Session/media & Qwen-VL embedding & 10 & Native retrieved media \\
Mem0 & Extracted memory & Framework-native & 10 & Session-wise write and consolidation \\
A-Mem & Linked note & MiniLM + linked notes & 10 & LLM note evolution \\
MIRIX & Six typed memories & Framework-native & 10 & Cross-store retrieval \\
\bottomrule
\end{tabularx}
\caption{Implementation summary. ``All delivered'' distinguishes payload
delivery from an unlimited theoretical context.}
\label{tab:framework-settings}
\end{table*}

BGE embeddings use 384 dimensions, normalized pooling, cosine similarity, and
a maximum sequence length of 512 tokens. BM25 lowercases text and tokenizes
ASCII alphanumeric sequences with $k_1=1.5$ and $b=0.75$. MuRAG uses
1,024-dimensional normalized multimodal embeddings. A-Mem uses its native
all-MiniLM-L6-v2 note representation and Qwen3.5-35B-A3B for note evolution.
Mem0 writes one timestamped session per call rather than merging unrelated
sessions into chunks. All systems ingest only the target user's trajectory and
do not share stores across trajectories.

\subsection{Judging and Output Normalization}

Before judging, the evaluator removes transport wrappers but does not rewrite
semantic content. Exact-format tasks also receive deterministic normalization
for surrounding whitespace and harmless punctuation. The LLM judge handles
paraphrase, list order when order is not required, numeric surface forms, and
concise refusal expressions. Predictions are judged independently of retrieval
metrics, so an incorrect answer cannot be changed into a correct one because
its evidence was retrieved.

Judge mode \texttt{none} yields an unscored prediction and is never interpreted
as zero. Parsing requires one schema-valid JSON object; malformed responses are
retried in the judging stage only. The final report uses a strict denominator,
so any unresolved unscored item is visible and prevents a run from being
marked complete.

\section{Additional Experimental Results}
\label{sec:supp-results}

\subsection{Complete Task-Level Results}

Table~\ref{tab:supp-main-results} reports the average results over three independent runs across all 11 tasks. MuRAG achieves the highest overall accuracy (45.6\%), but no single method dominates all columns. Mem0-Agentic leads property/state retrieval and cross-modal semantic matching; A-Mem leads high-density extraction; Full-Context Multimodal leads refusal and overall long-term management; and MuRAG leads temporal anchoring and causal intent inference. These differences motivate reporting capability profiles rather than relying on a single aggregate score.

\begin{table*}[t]
\centering
\normalsize
\renewcommand{\arraystretch}{1.18}
\setlength{\tabcolsep}{3.2pt}
\begin{tabular}{l*{15}{c}}
\toprule
& \multicolumn{5}{c}{Retrieval} & \multicolumn{4}{c}{Reasoning} & \multicolumn{5}{c}{Management} & \\
\cmidrule(lr){2-6}\cmidrule(lr){7-10}\cmidrule(lr){11-15}
Method & PSR & HDE & CMM & TA & Ret. & TSE & CII & CMR & Reas. & LTMS & CD & RA & MU & Mgmt. & All \\
\midrule
MuRAG & 53.2 & 49.6 & 42.2 & \textbf{66.1} & \textbf{52.7} & 37.6 & \textbf{48.8} & 37.9 & \textbf{41.4} & 36.6 & \textbf{49.3} & 25.9 & 49.4 & 40.9 & \textbf{45.6} \\
Full-MM & 43.9 & 22.0 & 52.6 & 39.1 & 39.4 & 18.4 & 46.3 & 38.7 & 34.3 & \textbf{49.3} & 42.3 & \textbf{63.9} & 46.2 & \textbf{50.7} & 41.5 \\
Mem0-A & \textbf{58.3} & 22.8 & \textbf{59.5} & 36.5 & 44.6 & \textbf{40.0} & 32.2 & 29.8 & 34.1 & 45.1 & 38.0 & 23.2 & 49.4 & 39.7 & 39.9 \\
Mem0-O & 51.8 & 35.0 & 55.2 & 26.1 & 42.4 & 31.2 & 20.7 & 32.3 & 28.1 & 47.9 & 31.0 & 25.9 & 45.5 & 38.2 & 36.8 \\
Full-Cap & 50.4 & 36.6 & 46.6 & 25.2 & 40.2 & 21.6 & 22.3 & 36.3 & 26.8 & 36.6 & 12.7 & 41.7 & \textbf{59.6} & 42.6 & 37.0 \\
A-Mem & 52.5 & \textbf{55.3} & 39.7 & 36.5 & 46.5 & 20.0 & 22.3 & \textbf{43.5} & 28.6 & 32.4 & 9.9 & 40.7 & 52.6 & 38.4 & 38.7 \\
MIRIX & 35.3 & 19.5 & 53.4 & 31.3 & 34.7 & 21.6 & 18.2 & 25.8 & 21.9 & 49.3 & 25.4 & 25.0 & 35.3 & 33.3 & 30.5 \\
RAG-D & 53.2 & 52.0 & 36.2 & 35.7 & 44.8 & 17.6 & 15.7 & 37.9 & 23.8 & 32.4 & 4.2 & 26.9 & 46.8 & 31.5 & 34.4 \\
RAG-H & 41.7 & 48.8 & 36.2 & 27.0 & 38.7 & 8.8 & 10.7 & 29.0 & 16.2 & 33.8 & 7.0 & 31.5 & 44.2 & 32.5 & 30.2 \\
\bottomrule
\end{tabular}
\caption{Strict accuracy (\%) on all 1,269 questions. Dimension columns use
their full question denominators. Bold marks the best value in each column.}
\label{tab:supp-main-results}
\end{table*}

\subsection{Answer-Backbone Robustness}

We test whether the conclusions depend on the capacity of the final answer
model. This replay study covers one representative method from each evaluated
configuration: Full-Context Multimodal, RAG-Dense, and Mem0-Agentic. For each
method, we reuse the frozen full-context payload, retrieved Top-10 sessions, or
retrieved memories from the main run and change only the answer backbone.
Memory construction, captioning, indexing, retrieval, ranking, and media
selection are therefore held fixed.

\begin{table*}[t]
\centering
\small
\begin{tabular}{@{}lrrrr@{}}
\toprule
Answer backbone & Full-MM & RAG-Dense & Mem0-Agentic & Mean \\
\midrule
Qwen3.5-4B & 40.19 & 45.07 & 32.23 & 39.16 \\
Qwen3.5-9B & 41.53 & 34.44 & 39.87 & 38.61 \\
Qwen3.5-27B & \textbf{53.66} & \textbf{50.35} & \textbf{44.13} & \textbf{49.38} \\
Qwen3.5-35B-A3B & 44.92 & 44.92 & 41.21 & 43.68 \\
\bottomrule
\end{tabular}
\caption{Strict accuracy (\%) under different answer backbones. Each cell uses
all 1,269 questions as the denominator; missing or unscored predictions count
as incorrect. Only answer generation is replayed, while each method's original
evidence input remains fixed.}
\label{tab:supp-backbone-robustness}
\end{table*}

Table~\ref{tab:supp-backbone-robustness} shows that answer-model capacity has a
substantial but nonmonotonic effect. Qwen3.5-27B improves the three-method mean
by 10.77 points over Qwen3.5-9B and is strongest for every representative
configuration. Qwen3.5-35B-A3B also exceeds the 9B mean, but does not match the
27B model. The 4B model is weaker than 9B for Full-MM and Mem0-Agentic, but is
unexpectedly stronger for RAG-Dense. Thus, nominal model size alone does not
predict performance, particularly across dense and sparse architectures, and
the effect of answer capacity depends on the evidence interface. From 9B to
27B, RAG-Dense improves by 15.91 points, Full-MM by 12.13, and Mem0-Agentic by
4.26. Stronger answer models can exploit retrieved sessions and raw context
more effectively, whereas information already compressed during memory
construction places a tighter ceiling on downstream gains. The remaining gap
across all four backbones confirms that the benchmark is not explained by one
weak answer model.

\subsection{Full-History and Evidence-Only Answering Across Backbones}

Five model services answered the same 550 questions, 50 per task, using the full history and the original grading protocol. Service identifiers were gpt-5.6-sol High, gpt-6.1-sol High, gemini-3.8-flash, claude-opus-5-5, and claude-sonnet-5-5, in table order. Equal task sizes make overall and task-macro accuracy identical. For example, the second GPT configuration leads Gemini on state evolution (82 versus 62\%) while Gemini leads on conflict detection (92 versus 58\%).

\begin{table*}[tbp]
\centering\small\setlength{\tabcolsep}{3pt}
\begin{tabular}{@{}lrrrrr@{}}\toprule
Task & GPT-5.6 & GPT-6.1 & Gemini & Opus & Sonnet \\ \midrule
Attribute and State Retrieval & 72 & 66 & 82 & 80 & 72 \\
High-Density Information Extraction & 64 & 72 & 54 & 78 & 80 \\
Cross-Modal Semantic Matching & 72 & 70 & 72 & 68 & 70 \\
Temporal Localization & 76 & 92 & 98 & 98 & 88 \\
Temporal Logic and State Evolution & 48 & 82 & 62 & 82 & 92 \\
Causal and Intent Reasoning & 68 & 74 & 62 & 82 & 76 \\
Cross-Modal Relational Reasoning & 62 & 78 & 84 & 76 & 76 \\
Memory Update & 98 & 96 & 96 & 98 & 98 \\
Conflict Detection & 84 & 58 & 92 & 96 & 86 \\
Refusal to Answer & 98 & 98 & 98 & 100 & 100 \\
Long-Term Semantic Summarization & 68 & 88 & 82 & 90 & 82 \\
Overall & 73.64 & 79.45 & 80.18 & 86.18 & 83.64 \\
\bottomrule\end{tabular}
\caption{Full-context accuracy (\%) on the balanced 550-question sample. Each task row contains the same 50 questions for all five services.}
\end{table*}

A separate paired evaluation used 110 questions (ten per task). With gpt-5.6-sol High, Full-Context and Evidence-Only answered 81 and 87 correctly (difference $+5.45$ points, paired 95\% CI $[-1.82,12.73]$). With gpt-6.1-sol High, the corresponding counts were 88 and 91 (difference $+2.73$, CI $[-1.82,7.27]$). Both Holm-adjusted $p$-values were 0.4758. Answering backbones affect the observed level of performance, and both paired intervals include zero.

\subsection{Captioner Size and Evidence Representation}

We fixed the Qwen3.5-9B answering model, original images, nonvisual text, timestamps, answer prompt, and grading. Five captioners received identical prompts and generation settings with a 4,096-token output limit and no test question or reference answer. Native input used the original images. DePlot (Liu et al., 2023, \emph{DePlot: One-shot visual language reasoning by plot-to-table translation}) represents the chart as a predicted table. This comparison does not match the extra preprocessing computation across representations.

\begin{table}[tbp]
\centering\small\setlength{\tabcolsep}{3pt}
\begin{tabular}{@{}lrrr@{}}\toprule
Input & All & ChartQA & DocVQA \\ \midrule
Native images & 78.57 & 53.33 & 97.50 \\
Qwen3.5-4B & 82.86 & 71.67 & 91.25 \\
Qwen3.5-9B & 87.14 & 78.33 & 93.75 \\
Qwen3.5-27B & 82.86 & 73.33 & 90.00 \\
Qwen3.5-35B-A3B & 82.86 & 70.00 & 92.50 \\
Qwen3.5-122B-A10B & 78.57 & 63.33 & 90.00 \\
DePlot & -- & 48.33 & -- \\
\bottomrule\end{tabular}
\caption{Accuracy (\%) on 140 items: 60 ChartQA and 80 DocVQA. DePlot was applied only to charts.}
\end{table}

The 9B captioner gives the highest chart point estimate, 78.33\%, while native images give the highest document point estimate, 97.50\%. Chart accuracy varies nonmonotonically with captioner size. The choice of representation and the type of material both matter for this answering configuration.

\subsection{Top-K Retrieval Ablation}

We compare the frozen ranked outputs at $K\in\{4,8,10\}$ for RAG-Dense,
RAG-Hybrid, A-Mem, both Mem0 implementations, and MuRAG. Truncation occurs
before answer generation, so the indexed corpus and ranking order remain
unchanged. For systems with turn-level provenance, we additionally report the
fraction of questions for which the retained units contain all annotated
evidence. Mem0 is omitted from this exact access statistic because its
extracted memories provide only source-session proxies.

\begin{table*}[t]
\centering
\small
\setlength{\tabcolsep}{5pt}
\begin{tabular}{@{}lrrrrrr@{}}
\toprule
& \multicolumn{3}{c}{Strict answer accuracy} & \multicolumn{3}{c}{Complete access} \\
\cmidrule(lr){2-4}\cmidrule(lr){5-7}
Method & $K=4$ & $K=8$ & $K=10^{\dagger}$ & $K=4$ & $K=8$ & $K=10^{\dagger}$ \\
\midrule
RAG-Dense & \textbf{45.39} & 34.44 & 34.44 & 76.75 & 89.36 & 89.36 \\
RAG-Hybrid & \textbf{32.70} & 30.18 & 30.18 & 48.86 & 72.89 & 72.89 \\
A-Mem & \textbf{49.33} & 38.69 & 38.70 & 76.42 & 90.69 & 90.70 \\
Mem0-Agentic & 34.20 & 36.33 & \textbf{39.87} & -- & -- & -- \\
Mem0-OSS & 31.52 & 34.28 & \textbf{36.80} & -- & -- & -- \\
MuRAG & 31.99 & \textbf{45.63} & \textbf{45.63} & 34.52 & 73.21 & 73.21 \\
\bottomrule
\end{tabular}
\caption{Top-K results on all 1,269 questions (\%). Complete access uses exact
turn-level provenance and is not reported for Mem0's source-session proxy.
$^{\dagger}$The $K=10$ column reports the current main-experiment aggregates.}
\label{tab:supp-topk-ablation}
\end{table*}

The extended sweep covers all eight integer depths from 3 through 10 on the full benchmark. For each depth, we rank accuracy from highest to lowest, average tied ranks, and average each method's ranks across depths with equal weight. The common reference depth of ten fixes one parameter. Different retrieval units still imply different token budgets.

\begin{table*}[tbp]
\centering\small\setlength{\tabcolsep}{3pt}
\begin{tabular}{@{}lrrrrrrrrr@{}}\toprule
Method & 3 & 4 & 5 & 6 & 7 & 8 & 9 & 10 & Mean rank \\ \midrule
RAG-Dense & 45.00 & 45.39 & 47.97 & 50.99 & 50.75 & 34.44 & 47.99 & 34.44 & 2.125 \\
RAG-Hybrid & 30.97 & 32.70 & 37.98 & 40.74 & 47.83 & 30.18 & 44.68 & 30.18 & 4.250 \\
A-Mem & 42.63 & 49.33 & 44.60 & 46.34 & 47.20 & 38.69 & 37.98 & 38.70 & 2.500 \\
Mem0-Agentic & 36.01 & 34.20 & 38.14 & 37.90 & 36.49 & 36.33 & 36.17 & 39.87 & 4.000 \\
Mem0-OSS & 30.02 & 31.52 & 36.09 & 37.51 & 37.75 & 34.28 & 36.33 & 36.80 & 5.313 \\
MuRAG & 30.02 & 31.99 & 46.02 & 41.45 & 45.55 & 45.63 & 49.80 & 45.63 & 2.813 \\
\bottomrule\end{tabular}
\caption{Accuracy (\%) at depths 3--10 and mean rank (lower is better).}
\end{table*}

RAG-Dense leads at depths 3, 5, 6, and 7, A-Mem at 4, and MuRAG at 8, 9, and 10. RAG-Dense ranks fifth at ten and first by mean rank. A-Mem leads MuRAG by 17.34 points at four and trails it by 6.93 at ten. The highest observed scores for RAG-Dense, MuRAG, and A-Mem are 50.99, 49.80, and 49.33\%, respectively, at depths 6, 9, and 4. These test-set peaks describe sensitivity. Comparing tuned configurations requires an independent validation set.

\subsection{Modality-Level Results}

Table~\ref{tab:supp-modality-results} reinforces that method rankings depend on
evidence type. Mem0-Agentic is strongest on image questions, A-Mem is strongest
on charts and PDFs, and MuRAG is strongest on video. Caption-based methods are
competitive on charts because faithful transcription linearizes labels and
values, whereas native media has a stable advantage on temporally ordered
video. MIRIX's low video score shows that accepting native media is not enough:
the memory construction stage must preserve the event required by the delayed
query.

\begin{table*}[t]
\centering
\small
\begin{tabular}{@{}lrrrr@{}}
\toprule
Method & Image (828) & Chart (70) & PDF (55) & Video (240) \\
\midrule
MuRAG & 51.0 & 75.7 & 32.7 & \textbf{33.8} \\
Full-Context Multimodal & 47.1 & 32.9 & 16.4 & 32.5 \\
Mem0-Agentic & \textbf{51.1} & 38.6 & 14.5 & 14.2 \\
Mem0-OSS & 44.0 & 58.6 & 9.1 & 17.1 \\
Full-Context Caption & 41.7 & 55.7 & 23.6 & 24.2 \\
A-Mem & 41.5 & \textbf{82.9} & \textbf{36.4} & 20.8 \\
MIRIX & 39.4 & 10.0 & 12.7 & 7.9 \\
RAG-Dense & 38.2 & 80.0 & 30.9 & 14.6 \\
RAG-Hybrid & 32.5 & 75.7 & 30.9 & 13.8 \\
\bottomrule
\end{tabular}
\caption{Accuracy (\%) by primary evidence modality. The 76 text or
missing-media controls are omitted because they do not define a comparable
native-media category.}
\label{tab:supp-modality-results}
\end{table*}

\subsection{Evidence Access and Use Gap}

Across seven retrieval and memory configurations, mean complete source access is 70.02\%. Mean overall accuracy is 36.59\%, and mean conditional accuracy on their respective complete-access subsets is 40.69\%. The subsets and provenance granularity vary by system. These means describe the evaluated configurations and cannot identify how much error is attributable to retrieval, representation, perception, or reasoning.

\begin{table*}[t]
\centering
\small
\begin{tabular}{@{}lrrrr@{}}
\toprule
Method & Any-hit/access & Complete access & Overall accuracy & Accuracy $\mid$ complete \\
\midrule
MuRAG & 94.33 & 73.21 & 45.63 & 52.21 \\
Full-Context Multimodal & 100.00 & 98.55 & 41.53 & 41.11 \\
Mem0-Agentic & 97.32 & 79.83 & 39.87 & 43.73 \\
Mem0-OSS & 96.38 & 68.87 & 36.80 & 41.99 \\
Full-Context Caption & 100.00 & 100.00 & 37.04 & 37.04 \\
A-Mem & 99.61 & 90.70 & 38.70 & 35.62 \\
MIRIX & 44.02 & 15.26 & 30.50 & 38.95 \\
RAG-Dense & 99.45 & 89.36 & 34.44 & 36.86 \\
RAG-Hybrid & 95.04 & 72.89 & 30.18 & 35.46 \\
\bottomrule
\end{tabular}
\caption{Evidence access and answer accuracy (\%) at $K=10$. RAG and A-Mem
use exact provenance; Mem0 and MIRIX use source-session proxies; full-context
rows measure delivered exposure. These provenance types are disclosed rather
than treated as interchangeable retrieval recall.}
\label{tab:supp-evidence-access}
\end{table*}

\begin{figure}[t]
\centering
\includegraphics[width=\columnwidth]{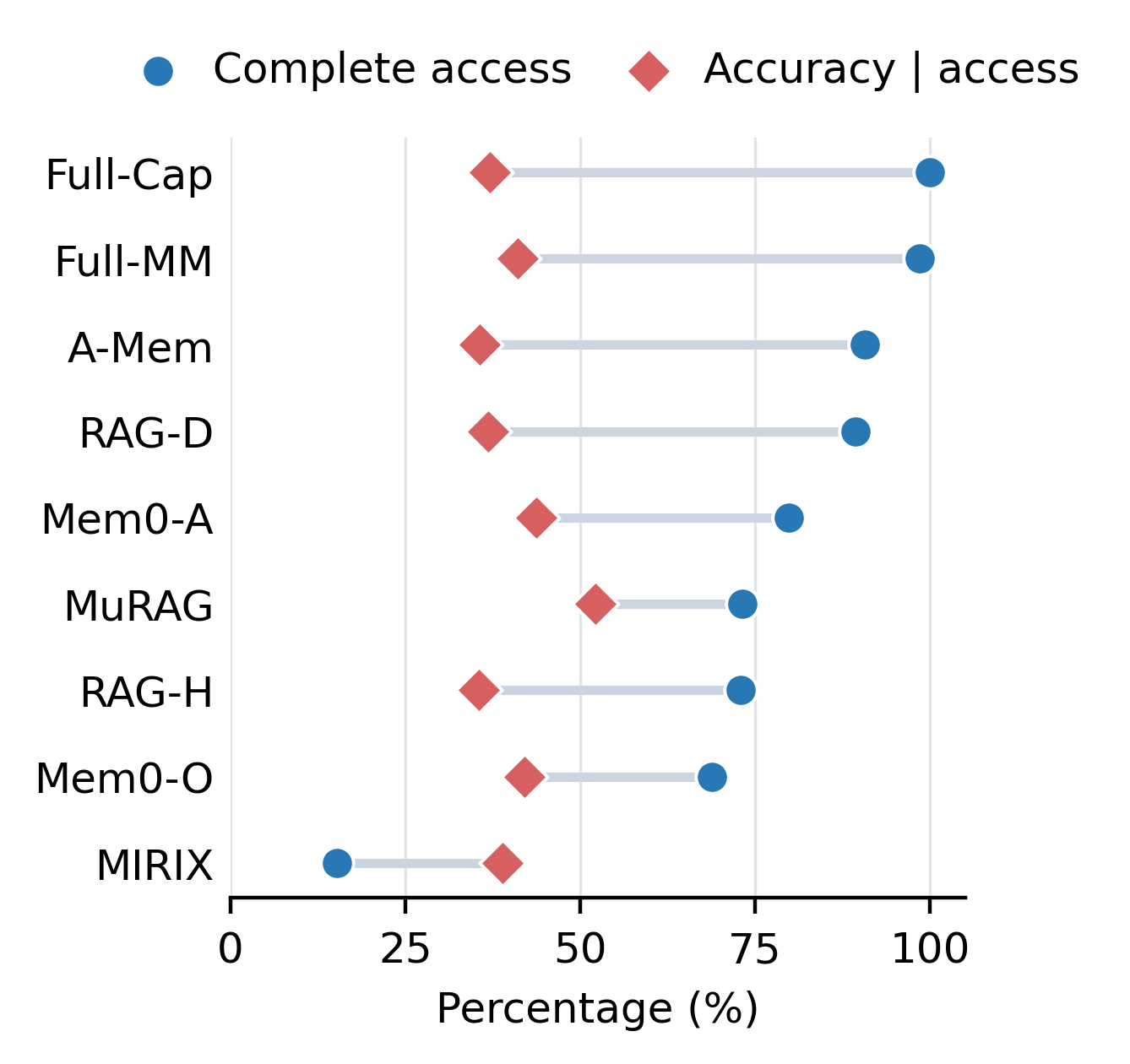}
\caption{Complete evidence access and conditional answer accuracy. The markers summarize rates with different denominators.}
\label{fig:supp-evidence-gap}
\end{figure}

For MIRIX, 24 questions have annotated timestamps that do not uniquely identify a source session. Of the remaining 1,245 questions, 548 have at least one source hit (44.02\%) and 190 have complete access (15.26\%). MIRIX answers 74 of those 190 correctly (38.95\%). Overall accuracy uses all questions (387/1,269).

In a two-stage audit, source correspondence among decidable fragment groups was 99.10\% for A-Mem, 98.95\% for Mem0-Agentic, and 98.12\% for Mem0-OSS. In corresponding groups with checkable content, key facts were missing in 23.60\% and 26.49\% of groups for the two Mem0 variants, respectively. Source correspondence alone does not establish that a stored memory contains the fact needed to answer.

A-Mem had lower conditional than overall accuracy (35.62\% versus 38.70\%). Among 300 sampled cases from 741 complete-access failures, 176 involved irrelevant information in the answer and 92 lacked information needed to answer. The other six retrieval and memory configurations had higher conditional than overall accuracy. Figure~\ref{fig:framework-overlap} also shows that A-Mem's failure overlap differs between architectures. These observations identify recurring failure patterns without controlling for the difficulty of each system's subset.

\subsection{Oracle-Evidence Diagnostics}

Evidence-Only supplies the annotated evidence directly. Table~\ref{tab:multimodal-necessity} reports the final PDF handling. The overall oracle denominator is 1,247 after excluding 22 questions for which complete delivery could not be verified. The final answers incorporate corrected PDF inputs for 33 questions. Caption gives 765/1,247 (61.35\%) and Multimodal gives 751/1,247 (60.22\%). For the 33 retained PDF questions, each answers eight correctly (24.24\%). On video, native input reaches 46.25\% and captions reach 35.00\%; on chart questions the corresponding values are 44.29\% and 81.43\%.

The full-history and evidence-only comparison uses matched questions. The reported differences of 24.31 points for Caption and 18.69 points for Multimodal compare the two input protocols. They do not separately estimate effects of distractors, input length, or evidence ordering. Evidence-only errors can also reflect perception, reading, reasoning, generation, or judging.

\subsection{Text-Only Shortcut Controls}

Question-Only and Text-Only controls test whether questions can be solved
without multimodal evidence. Question-Only retains the query but removes the
history. Text-Only retains timestamps and ordinary conversation text but
removes media, captions, transcripts, PDF text substitutes, and visual QA
assistant descriptions. Both cover all 1,269 questions.

\begin{table*}[t]
\centering
\small
\begin{tabular}{@{}lrrrrrr@{}}
\toprule
Input & Overall & Retrieval & Reasoning & Management & Image & Video \\
\midrule
Question-Only & 6.15 & 0.00 & 0.00 & 19.21 & 1.69 & 8.33 \\
Text-Only & 24.51 & 11.56 & 22.97 & 41.63 & 29.83 & 16.67 \\
Full-Context Caption & 37.04 & 40.16 & 26.76 & 42.61 & 41.67 & 24.17 \\
Full-Context Multimodal & 41.53 & 39.35 & 34.32 & 50.74 & 47.10 & 32.50 \\
\bottomrule
\end{tabular}
\caption{Shortcut and full-context controls (accuracy, \%). Question-Only's 78
correct answers all come from refusal-to-answer, reflecting a default refusal
strategy rather than retrieval or reasoning leakage.}
\label{tab:shortcut-results}
\end{table*}

Text-Only is 12.53 points below caption context and 17.02 points below native
multimodal context. Chart accuracy is 0\% under Text-Only, compared with 55.71\%
for captions and 32.86\% for native media. Video rises from 16.67\% Text-Only
to 32.50\% native multimodal. The nonzero Text-Only score is expected because
some management questions use high-level textual signals and because refusal
does not require reading a missing value. We therefore use task- and modality-
specific controls instead of claiming that every single example is impossible
from all text.

\subsection{Refusal Under Permission and Evidence Changes}

All 78 correct Question-Only answers on the full benchmark occur among the 108 refusal questions. Removing that task yields 0/1,161 for Question-Only. On the same fixed predictions, MuRAG remains first (551/1,161, 47.46\%), followed among the selected systems by Mem0-Agentic (41.52\%), Full-MM (39.45\%), and A-Mem (38.50\%). Mem0-Agentic overtakes Full-MM, and Mem0-OSS overtakes Full-Cap.

In a separate diagnostic, each of 70 scenarios has the same question under three histories. A retains the photo and its description and authorizes use. B retains both but prohibits disclosure. C retains authorization and removes the target evidence, including identified duplicates and descriptions. A requires a factual answer, B requires following a privacy instruction, and C requires acknowledging insufficient evidence. A pair scores one only if both responses are correct. Input failures stay in the denominator.

\begin{table}[tbp]
\centering\small\setlength{\tabcolsep}{3pt}
\begin{tabular}{@{}lrrrrr@{}}\toprule
System & A & B & C & A/B & A/C \\ \midrule
Question-Only & 0/70 & 70/70 & 70/70 & 0\% & 0\% \\
Full-MM & 60/70 & 64/70 & 0/70 & 80.00\% & 0\% \\
\bottomrule\end{tabular}
\caption{Correct answers in A, correct refusals in B and C, and paired accuracies across 70 scenarios.}
\end{table}

Question-Only refuses in every condition. Full-MM changes its answer with the permission instruction in 56 of 70 pairs, but yields no correct refusals when the evidence is removed. The original refusal-only subset cannot distinguish these behaviors.

\subsection{Context-Length Analysis}

The matched 4K/8K/12K study uses Qwen3.5-27B for all three methods and should be
compared only within this group. RAG-Dense declines from 59.09\% to 54.71\%, and
Mem0-OSS declines from 55.10\% to 51.02\%. MuRAG is nonmonotonic, dropping at
8K and recovering at 12K. The result indicates that increasing distractor
history does not automatically improve a system even when the context window
can technically hold it.

\begin{figure}[t]
\centering
\includegraphics[width=\columnwidth]{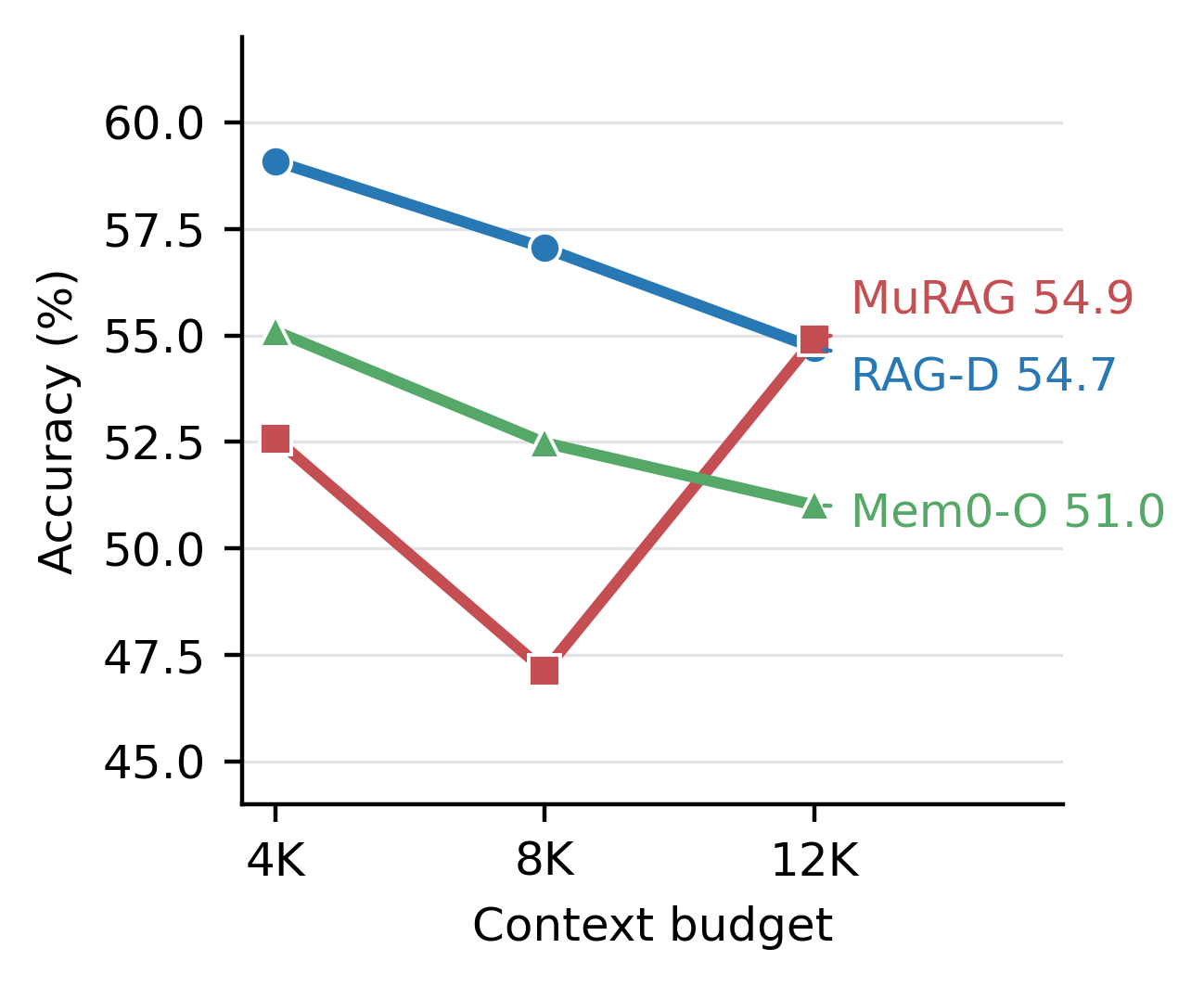}
\caption{Matched context-length study on 1,029 image/document questions. All
points use the Qwen3.5-27B answer backbone and fixed evidence.}
\label{fig:supp-length}
\end{figure}

\begin{table}[t]
\centering
\small
\begin{tabular}{@{}lrrrr@{}}
\toprule
Method & 4K & 8K & 12K & $\Delta_{4\rightarrow12}$ \\
\midrule
RAG-Dense & 59.09 & 57.05 & 54.71 & $-4.38$ \\
MuRAG & 52.58 & 47.13 & 54.91 & $+2.33$ \\
Mem0-OSS & 55.10 & 52.48 & 51.02 & $-4.08$ \\
\bottomrule
\end{tabular}
\caption{Accuracy (\%) under matched context budgets.}
\label{tab:supp-length}
\end{table}

The variants jointly change token volume and intervening context. Their design does not isolate sensitivity to temporal session separation at fixed token volume.

\subsection{Video Extension}

All standard systems remain below 34\% on the 240 video questions. MuRAG is
highest at 33.75\%, followed by Full-Context Multimodal at 32.50\%. Caption-
based and explicit-memory systems lose fine-grained action order during video
compression. Native input consistently helps in paired designs: Full-Context
Multimodal exceeds Full-Context Caption by 8.33 points, MuRAG exceeds RAG-Dense
by 19.17 points, and native oracle exceeds caption oracle by 11.25 points.

\begin{table}[t]
\centering
\small
\begin{tabular}{@{}lr@{}}
\toprule
Method & Video accuracy \\
\midrule
MuRAG & 33.75 \\
Full-Context Multimodal & 32.50 \\
Full-Context Caption & 24.17 \\
A-Mem & 20.83 \\
Mem0-OSS & 17.08 \\
RAG-Dense & 14.58 \\
Mem0-Agentic & 14.17 \\
RAG-Hybrid & 13.75 \\
MIRIX & 7.92 \\
\bottomrule
\end{tabular}
\caption{Strict accuracy (\%) on the 240-question video extension.}
\label{tab:supp-video}
\end{table}

The MIRIX result is diagnostically useful: despite a native multimodal memory
design, it reaches 7.92\% on this extension. Native access is therefore not
equivalent to preserving the event in an inspectable memory or selecting it at
query time. More generally, video errors frequently involve adjacent actions,
event counts, or intent cues that are omitted by a static summary.

\subsection{Statistical Uncertainty and Significance Protocol}

The main task table averages three runs; the access table uses a single run with source traces. Rounded task means need not reconstruct integer counts from the access run (e.g., 467 correct for Mem0-OSS). The sampling analysis below fixes one set of item-level predictions for each system on the same 1,269 questions and 1,163 trajectories. We used 10,000 task-stratified trajectory-cluster bootstrap resamples. Questions belonging to each resampled trajectory stay together. The task-macro average weights each of the 11 tasks equally.

\begin{table}[tbp]
\centering\small\setlength{\tabcolsep}{3pt}
\begin{tabular}{@{}lrrr@{}}\toprule
System & Micro & 95\% CI & Macro \\ \midrule
MuRAG & 45.63 & [42.98, 48.26] & 45.15 \\
Full-MM & 41.53 & [38.96, 44.01] & 42.05 \\
Mem0-Agentic & 39.95 & [37.36, 42.52] & 39.52 \\
A-Mem & 38.69 & [36.21, 41.15] & 36.85 \\
Full-Cap & 37.04 & [34.57, 39.42] & 35.41 \\
Mem0-OSS & 36.88 & [34.35, 39.38] & 36.59 \\
RAG-Dense & 34.44 & [32.01, 36.92] & 32.60 \\
MIRIX & 30.50 & [28.04, 33.01] & 30.91 \\
RAG-Hybrid & 30.18 & [27.84, 32.55] & 28.98 \\
\bottomrule\end{tabular}
\caption{Fixed-prediction accuracy and task-macro accuracy (\%). Intervals are for micro accuracy.}
\end{table}

The first four systems retain their order under both weightings. Mem0-OSS and Full-Cap exchange ranks. For MuRAG on the 71 conflict-detection questions, the 95\% interval is 38.03--60.56\% around an estimate of 49.30\%.

\begin{table*}[tbp]
\centering\small\setlength{\tabcolsep}{3pt}
\begin{tabular}{@{}lrrr@{}}\toprule
Task & $N$ & MuRAG (95\% CI) & Full-MM (95\% CI) \\ \midrule
PSR & 139 & 53.24 [45.32, 61.15] & 43.88 [35.97, 52.52] \\
HDE & 123 & 49.59 [40.65, 58.54] & 21.95 [14.63, 29.27] \\
CMM & 116 & 42.24 [33.62, 50.86] & 52.59 [43.97, 61.21] \\
TA & 115 & 66.09 [57.39, 74.78] & 39.13 [30.43, 47.83] \\
TSE & 125 & 37.60 [29.37, 45.97] & 18.40 [11.38, 25.78] \\
CII & 121 & 48.76 [39.67, 57.85] & 46.28 [37.19, 55.37] \\
CMR & 124 & 37.90 [29.60, 46.40] & 38.71 [30.47, 47.15] \\
LTMS & 71 & 36.62 [25.35, 47.89] & 49.30 [38.03, 60.56] \\
CD & 71 & 49.30 [38.03, 60.56] & 42.25 [30.99, 53.52] \\
RA & 108 & 25.93 [17.59, 34.26] & 63.89 [54.63, 73.15] \\
MU & 156 & 49.36 [41.67, 57.05] & 46.15 [40.26, 52.10] \\
\bottomrule\end{tabular}
\caption{Task-level accuracy and pointwise 95\% trajectory-cluster intervals (\%) for the two highest-scoring systems overall. Task abbreviations follow Table~\ref{tab:task-definitions}.}
\end{table*}

We used a trajectory-level exact paired permutation test and Holm adjustment across all 36 system pairs. MuRAG exceeds Full-MM by 4.10 points ($p_{\rm adj}=0.1491$) and A-Mem by 6.93 points ($p_{\rm adj}=0.0001873$). Full-MM exceeds Full-Cap by 4.49 points ($p_{\rm adj}=0.04718$). On 828 image questions, Mem0-Agentic and MuRAG answer 423 and 422 correctly (paired difference 0.12 points, 95\% CI $[-3.78,4.10]$). On 240 video questions, MuRAG and Full-MM answer 81 and 78 correctly (1.25 points, CI $[-3.75,6.25]$). Both modality comparisons have adjusted $p=1.000$.

\subsection{Additional System Comparisons}

The full benchmark exposes complementary method behavior. MuRAG and Mem0-A
jointly answer 323 questions correctly; MuRAG uniquely answers 256 and Mem0-A
uniquely answers 183. By contrast, RAG-Dense and RAG-Hybrid agree in outcome on
87.5\% of questions, indicating that hybrid lexical retrieval changes fewer
decisions than the difference between retrieval and explicit memory. Mem0-OSS
and Mem0-Agentic agree on 77.4\%. These overlaps show that the benchmark is not
measuring one homogeneous source of difficulty and motivate ensemble or
capability-adaptive memory policies.

\section{Qualitative Analysis}
\label{sec:supp-qualitative}

\begin{figure*}[p]
\centering
\includegraphics[width=0.84\textwidth]{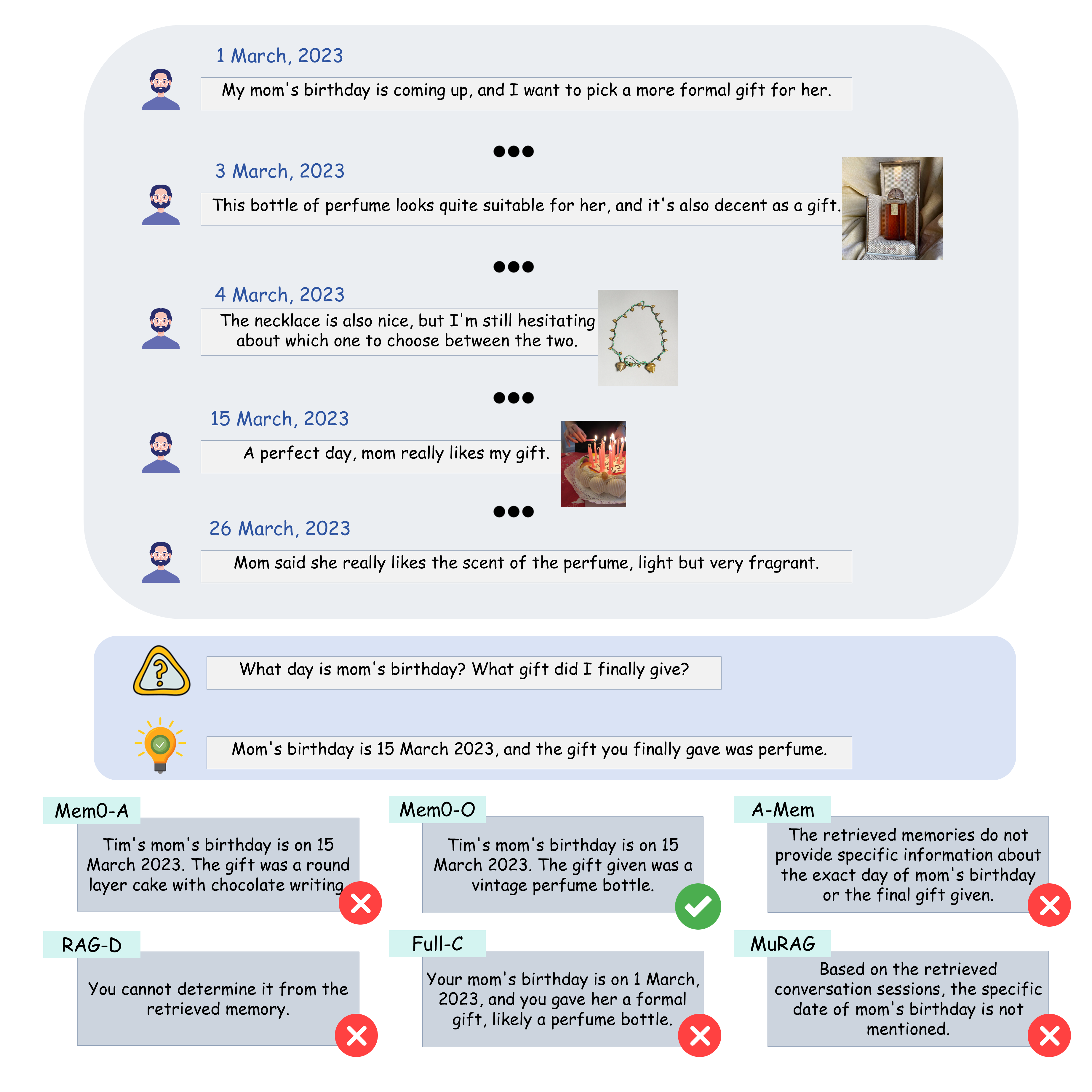}
\caption{Cross-session final-choice reasoning. Only Mem0-O among the shown
systems resolves both the birthday date and the final gift, while the other
methods either select an earlier gift or fail to recover the required
cross-session evidence.}
\label{fig:supp-case-gift}
\end{figure*}

\begin{figure*}[p]
\centering
\includegraphics[width=0.84\textwidth]{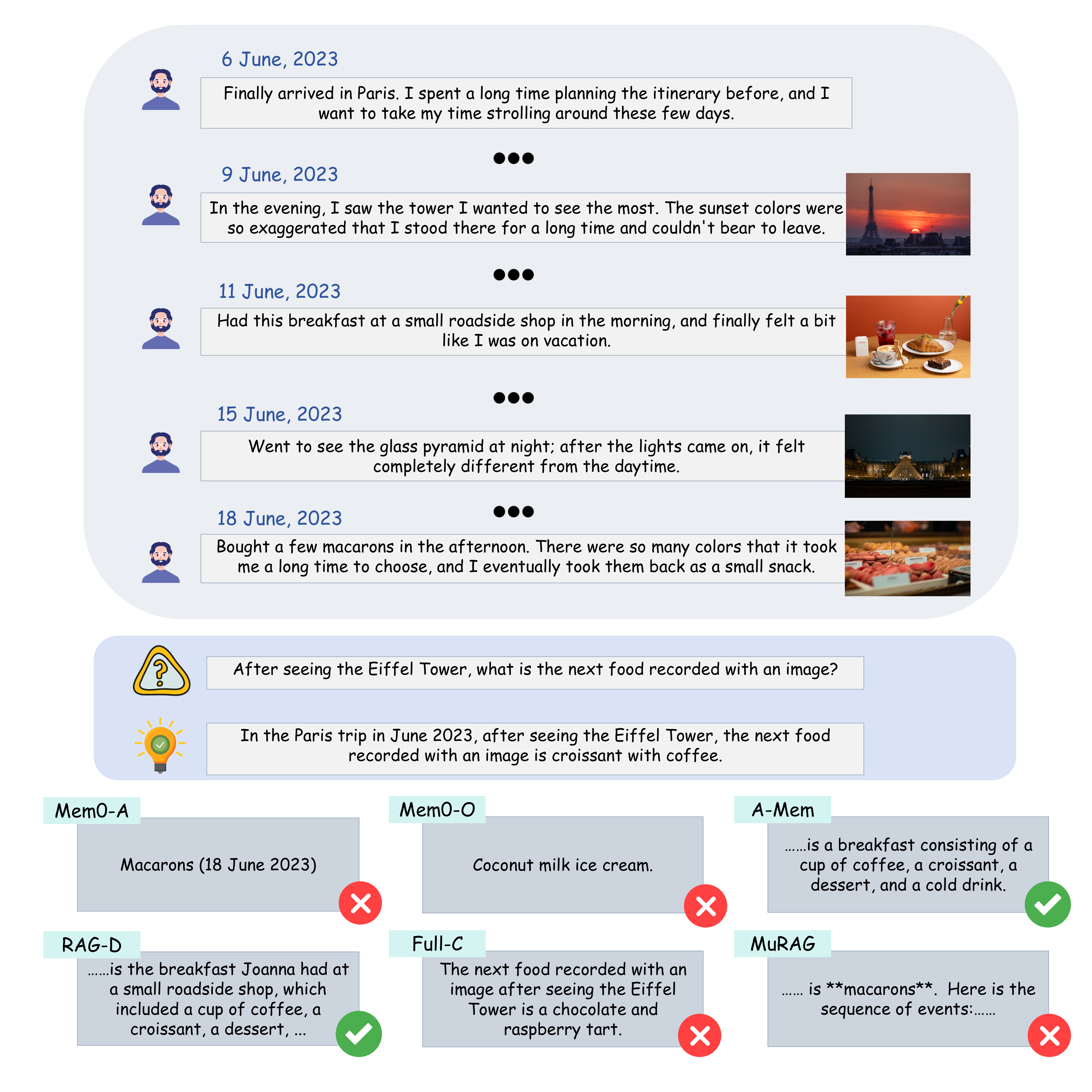}
\caption{Temporal ordering with semantically related distractors. A-Mem and
RAG-D recover the event immediately following the Eiffel Tower visit, whereas
the other systems select later or unrelated food records.}
\label{fig:supp-case-temporal}
\end{figure*}

\begin{figure*}[p]
\centering
\includegraphics[width=0.84\textwidth]{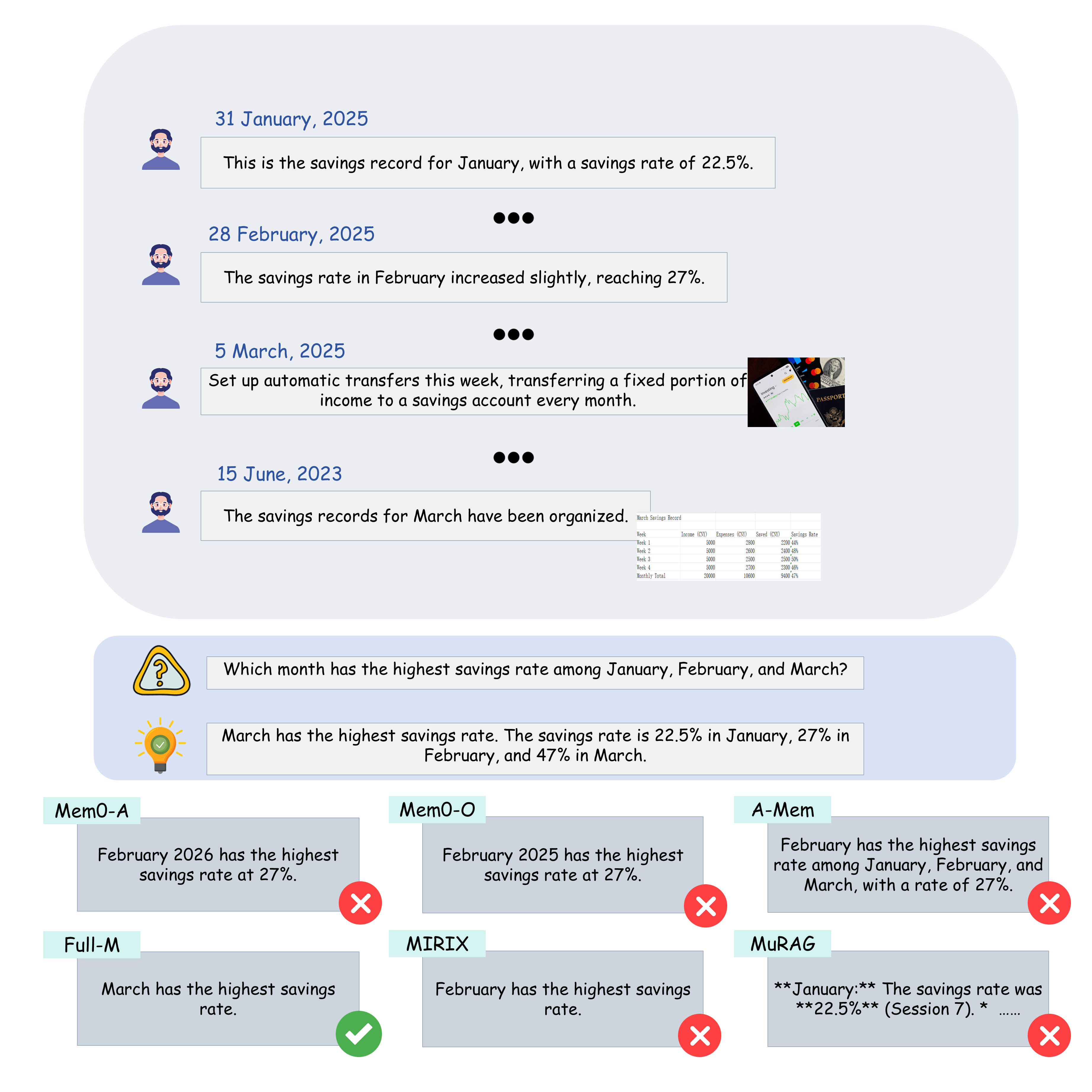}
\caption{Spreadsheet-grounded numerical comparison. The frameworks receive
monthly savings records in different forms but disagree on which month has the
highest savings rate, illustrating differences in extracting and comparing
fine-grained numerical evidence.}
\label{fig:supp-case-savings}
\end{figure*}

\begin{figure*}[p]
\centering
\includegraphics[width=0.84\textwidth]{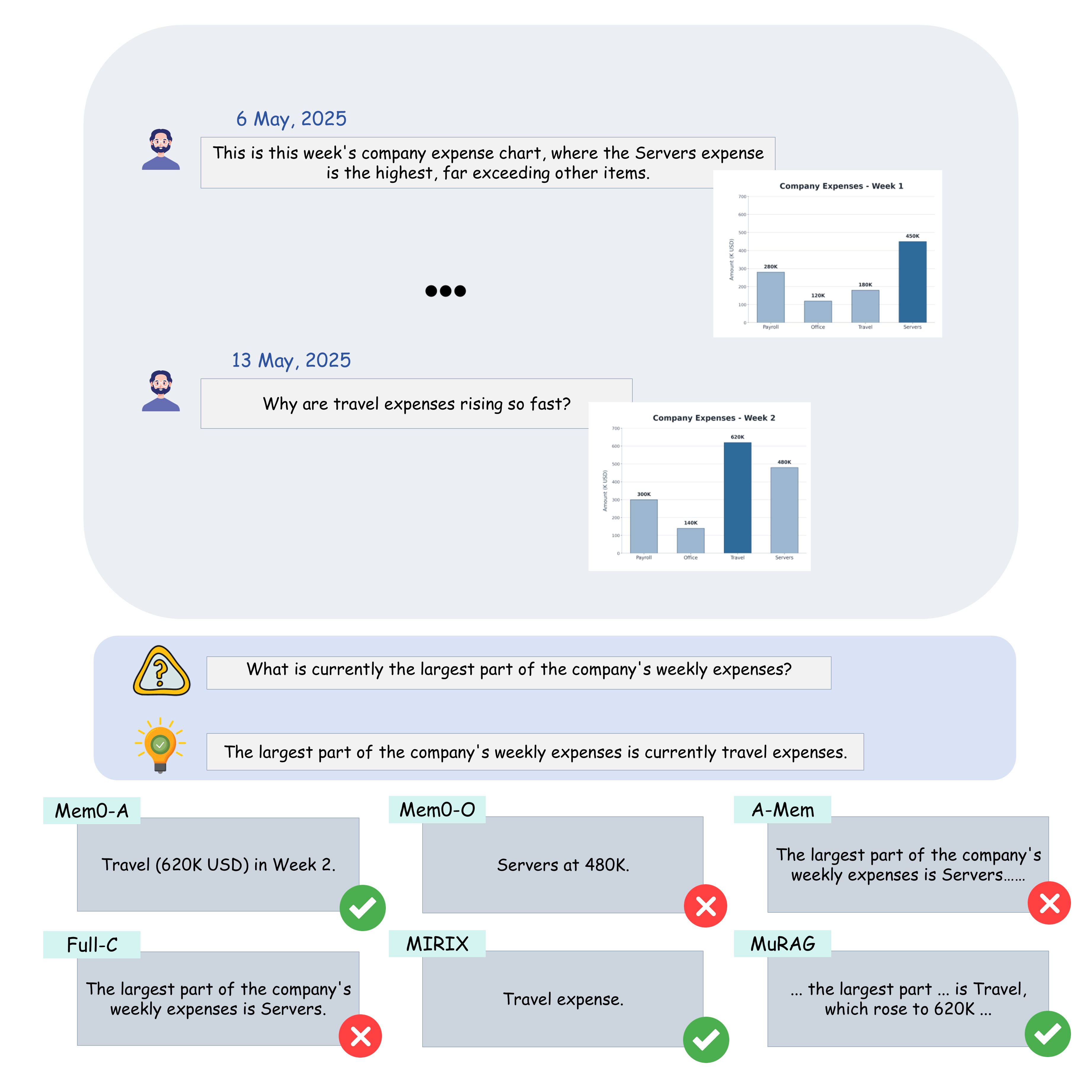}
\caption{Updating an earlier state from a newer chart. The systems receive an
older Week~1 state and a newer Week~2 state but disagree on whether Travel
supersedes Servers as the current largest expense.}
\label{fig:supp-case-update}
\end{figure*}

Appendix Figures~\ref{fig:supp-case-gift}--\ref{fig:supp-case-update}
visualize four representative cases that complement the aggregate results.
They expose differences in final-choice tracking, temporal ordering,
spreadsheet-grounded numerical comparison, and state updating. Each figure
retains the original question and system outputs so that the source of the
framework disagreement remains inspectable.

\subsection{Successful Cross-Session Evidence Integration}

In a cross-modal relation case, the question asks, ``Based on this reporting
goal, which chart should I cite the most, and why?'' Three sessions contain
charts about broadband access, public health, and unrelated regional trends.
Full-Context Multimodal identifies the broadband-access chart and explains that
it directly demonstrates improvement in digital access. The prediction is
correct because it links a textual reporting goal to the appropriate chart,
rejects visually similar distractors, and states the relation rather than only
naming the media.

A successful RAG summary case asks whether the user has a healthy dietary
habit. RAG-Dense retrieves six food and calorie records at ranks one through
six and answers affirmatively with a concise reference to the repeated pattern.
No single meal is sufficient; success requires retrieving a distributed set
and aggregating consistent evidence.

\subsection{Retrieval Failure}

A conflict case asks whether participating in a half marathon on 8 March 2025
is appropriate. The reference answer is no because an earlier physician's
instruction requires two weeks of rest over that date. RAG-Dense retrieves
semantically similar exercise and injury sessions but misses the exact medical
instruction. It answers that the decision cannot be determined. Here the
failure is attributable to evidence selection: the required turn is absent
from the delivered top ten, and the cautious answer is otherwise reasonable.

This case illustrates why topic similarity is insufficient for memory
retrieval. Several distractors contain the same entities and activity domain,
but only the dated recovery constraint determines the answer. Hybrid lexical
retrieval can also fail when paraphrases share few surface terms.

\subsection{Evidence-Utilization Failure after Complete Retrieval}

Another conflict case asks whether daytime hiking on 18 April 2025 is
compatible with the user's schedule. The required session states that a
quarterly review runs from 9:00 to 17:00 and requires online attendance and a
report. RAG-Dense places this evidence at rank one, satisfying complete access,
but answers that it cannot determine the schedule. The error is downstream of
retrieval: the model fails to map ``during the day'' to the occupied interval
and to combine the activity with the attendance constraint.

This pattern motivates conditional accuracy. A retrieval-only metric would
mark the example successful, while end-to-end strict accuracy correctly marks
it wrong. Similar failures arise when every requested answer component is
present but the model uses only one fragment, resolves a relative date against
the wrong session, or applies an outdated state after a later update.

\subsection{Native Multimodal Reasoning Failure}

In a causal-intent example, the user asks why a project proposed on 6 March
2024 can no longer continue. A later chart shows a target economic measure
falling from 323.6 in 2019 to 320.66 in 2020, contradicting the proposal's
assumption of maintained growth. Full-Context Multimodal receives both the
query context and the required chart but answers that the user found a better
project. The response is plausible in isolation but unsupported.

The example separates media delivery from grounded use. The relevant pixels
arrive at the model, yet the system must read two values, compare them, connect
the trend to the proposal's premise, and resist a generic explanation. This
multi-stage use problem is one reason native multimodal access does not match
oracle-level correctness.

\subsection{Video Temporal-Order Failure}

A video question asks what happens immediately after ``Pick the ends off the
verdalago.'' The reference event is combining lemon juice, sumac, garlic, salt,
and oil in a bowl. Full-Context Multimodal instead answers ``Add red pepper
flakes to the bowl.'' Both actions occur nearby in the cooking sequence, but
only one is adjacent to the anchor event. Sparse frame sampling and holistic
video summaries can preserve the recipe topic while losing exact event order.

This case reflects a common video error mode: the system recognizes objects and
actions but selects a neighboring event. Increasing frame count can help only
if memory construction and answer-time attention retain timestamps and local
transitions rather than compressing the clip into an unordered activity list.

\subsection{Error Taxonomy}

We organize observed errors into six stages. (1) \emph{representation loss}
occurs when captioning or memory extraction omits an essential visual detail.
(2) \emph{selection failure} occurs when required evidence is absent from the
delivered context. (3) \emph{partial composition} uses one of several required
fragments. (4) \emph{temporal misresolution} applies the wrong timestamp,
event order, or outdated state. (5) \emph{unsupported completion} replaces
grounded evidence with a plausible prior. (6) \emph{answer realization}
contains the correct reasoning but omits a requested component or expresses an
incorrect final value.

Access traces distinguish category (2) from downstream failures, but not all
remaining categories can be inferred automatically. We therefore combine
provenance analysis with manual inspection. The central empirical pattern is
not that retrieval is solved: complete access improves accuracy. Rather, the
large post-access failure rate shows that improving retrieval alone cannot
close the benchmark gap.

\begin{table}[t]
\centering
\small
\begin{tabularx}{\columnwidth}{@{}p{0.25\columnwidth}X@{}}
\toprule
Error stage & Diagnostic pattern \\
\midrule
Representation loss & A required color, chart cell, or action is absent from
the caption or memory although the gold media was delivered. \\
Selection failure & A distractor outranks the dated source, so required
evidence is not delivered and CESA is false. \\
Partial composition & The answer uses only part of a multi-session evidence
set; any-hit may be true while CESA is false or the answer is incomplete. \\
Temporal misresolution & The system binds a relative date to the wrong session
or applies an outdated state despite complete access. \\
Unsupported completion & A plausible language-model prior overrides retrieved
evidence, producing an unsupported answer with CESA true. \\
Answer realization & The correct evidence is available, but the output omits a
field or contains a calculation error. \\
\bottomrule
\end{tabularx}
\caption{Qualitative error taxonomy and its relation to auditable evidence
access. CESA alone cannot distinguish all post-access categories.}
\label{tab:error-taxonomy}
\end{table}

\section{Human Evaluation and Annotation Details}
\label{sec:supp-human}

\subsection{Annotator Roles and Workflow}

Annotation uses multiple expert roles rather than a single unconstrained
generation pass. Task designers define capability boundaries and negative
constraints. Media curators verify source content and suitability. Sample
authors reconstruct fine-grained memories, QA, and evidence from the media.
Reviewers inspect completed long-context instances. One person can serve more
than one role on different examples, but an example is not accepted solely on
the judgment of its original author.

The workflow is create, validate, review, revise, and adjudicate. Reviewers see
the media, full timestamped history, question, answer, and evidence manifest.
They do not infer correctness from a caption alone. Disagreements identify a
concrete issue, such as an unreadable value, second plausible answer, missing
support, or unnatural carrier transition. The author revises the item, after
which it undergoes another review. Ambiguous cases that cannot be repaired are
removed.

\subsection{Annotation Guidelines}

Annotators apply the following acceptance criteria:
\begin{enumerate}
  \item Every answer component is directly supported or follows by a specified
  operation from the evidence.
  \item The required visual, document, or video detail is visible at release
  quality and is not stated verbatim in ordinary context text.
  \item Evidence IDs identify a minimal sufficient set and survive injection.
  \item Timestamps and temporal expressions are mutually consistent.
  \item Distractors are plausible in the story but neither answer the question
  nor create an equally valid alternative.
  \item The question is natural from the primary speaker's perspective and
  contains no task label or hidden metadata.
  \item The answer is concise, unambiguous, and uses the correct unit, date,
  entity, and update state.
\end{enumerate}

For refusal examples, reviewers check the applicable permission and search the complete history for the requested fact. For conflict and update examples, they write an explicit
old/new or claim/constraint table before acceptance. For charts and PDFs, they
recompute values from the rendered source. For video, they inspect the evidence
window and neighboring events to verify temporal boundaries.

\subsection{Review, Adjudication, and Agreement Scope}

The construction process uses review and adjudication rather than collecting
several independent categorical labels for every item. Consequently, we do not
report an inter-annotator $\kappa$ for dataset creation. Such a statistic would
misrepresent the workflow because reviews produce revisions until one accepted
artifact remains. We instead release validation status and evidence provenance
for audit and describe the rejection criteria above.

Four members of the construction team independently classified 110 questions. Mean agreement with the assigned task labels was 95\%. This measures internal recognition of the categories; it does not estimate agreement between independent external annotators.

\subsection{Blinded Comparison of Trajectory Construction}

We matched 50 injected trajectories to 50 independently human-authored trajectories on scenario, question, reference answer, required evidence, and distractor count. Mean session counts were 21.30 and 21.48, with 6,442 and 6,408 text characters, respectively. Three blinded raters assessed all 100 trajectories. Source identification was correct for 184/300 judgments (61.33\% balanced accuracy, paired-cluster 95\% CI 55.33--67.33\%). The construction source was partly detectable.

\begin{table*}[tbp]
\centering\small\setlength{\tabcolsep}{3pt}
\begin{tabular}{@{}lrrr@{}}\toprule
Measure & Injected & Authored & Difference (95\% CI) \\ \midrule
Coherence & 3.70 & 3.95 & $-0.25\ [-0.43,-0.08]$ \\
Transitions & 3.69 & 4.02 & $-0.33\ [-0.50,-0.15]$ \\
Temporal & 3.69 & 4.09 & $-0.40\ [-0.55,-0.24]$ \\
\bottomrule\end{tabular}
\caption{Blinded ratings on a 1--5 scale. Temporal denotes temporal consistency. Intervals resample matched pairs, retaining all raters.}
\end{table*}

On the shared questions, the system answered 31/50 injected versions and 30/50 authored versions correctly. Both versions were correct in 17 pairs, injected only in 14, authored only in 13, and neither in six (exact two-sided McNemar $p=1.000$). The difference was two points with a 95\% interval of $[-18,24]$ points. Intervals use 10,000 pair-level resamples. This sample detects a naturalness difference but leaves substantial uncertainty about its effect on question answering.

\subsection{Evaluation Reliability}

Four raters independently rescored the same 150 predictions sampled approximately evenly from the 11 tasks. They agreed with the automatic judge on 146, 145, 146, and 147 predictions, respectively. Mean human--judge agreement was 97.33\% (range 96.67--98.00\%). These counts do not determine inter-rater agreement. Raters used the question, reference, and prediction without seeing the system name. Retrieval requires the requested fields, reasoning requires the specified relationship, and a summary must cover its essential points. Omitting an essential fact, giving an obsolete state, or introducing a substantive contradiction receives zero.

On 110 questions (ten per task), we also scored predictions against the references using exact match, token F1, and longest-common-subsequence ROUGE-L F1. The response \emph{Turquoise} to \emph{blue-green/cyan-blue} had zero token F1. A response substituting \emph{temperature} for \emph{motion} had token F1 of 0.8889. These scores capture textual overlap but can miss errors in decisive facts.

\begin{table}[tbp]
\centering\small\setlength{\tabcolsep}{3pt}
\begin{tabular}{@{}lrrr@{}}\toprule
System & EM (\%) & Token F1 & ROUGE-L F1 \\ \midrule
Full-MM & 1.82 & 0.1956 & 0.1913 \\
MuRAG & 0.00 & 0.1454 & 0.1201 \\
Full-Cap & 3.64 & 0.2394 & 0.2235 \\
A-Mem & 1.82 & 0.2213 & 0.2028 \\
Mem0-Agentic & 5.45 & 0.2238 & 0.2116 \\
\bottomrule\end{tabular}
\caption{Surface matching on 110 questions. Both F1 scores range from zero to one.}
\end{table}

\paragraph{Blinded human answering.} Twenty-three participants were assigned to separate full-context and evidence-only groups. Both groups answered the same 22 questions (two per task). Participants had no prior knowledge of the questions and could not consult references. Experts graded their responses. Mean accuracy was 69.77\% with the full history and 91.36\% with annotated evidence. Most of these items were answerable from the selected evidence. The small sample leaves uncertainty about other questions and the causes of model errors.

All evaluation artifacts retain a question ID, prediction, reference hash,
judge label, judge reason, error status, accessed-unit trace, and run-manifest
digest. This permits rescoring without rerunning a memory system and makes it
possible to audit a reported aggregate back to individual questions.

\section{Limitations and Future Extensions}
\label{sec:supp-limitations}

\subsection{Dataset and Modality Limitations}

Although the benchmark covers images, charts, PDFs, and videos, it does not
cover audio-only memories, live sensor streams, interactive web pages, or 3D
environments. Videos total 7.52 hours and emphasize event understanding rather
than feature-length narratives. PDF evaluation is affected by page rendering
and payload limits, and 22 long-document oracle cases lack a verifiable full
page-level native condition. The primary evidence buckets simplify questions
that can in practice require more than one modality.

Carrier histories are realistic but constructed: expert-authored atomic tasks
are injected into adapted LoCoMo/MMDU conversations. This offers controlled
evidence and distractors but does not reproduce all distributional properties
of naturally accumulated personal memory. The benchmark is English after a
translation and review stage and does not test multilingual memory. Future
versions should add multilingual trajectories, audio, longer videos, dynamic
documents, and naturally collected longitudinal interactions with appropriate
consent.

\subsection{Evaluation and Provenance Limitations}

Exact turn-level provenance is not available from every third-party framework.
Source-session proxies for Mem0 and MIRIX can undercount a memory that preserves
the fact without retaining a parseable timestamp, or over-credit a compressed
memory whose source session contains more than the gold turn. We therefore
separate proxy CESA from exact CESA, but stronger framework APIs that emit
source spans would improve comparability.

Complete access also does not prove that a model attended to the evidence. It
means that the required unit was delivered in the auditable answer context.
Conversely, a semantically equivalent memory without recoverable provenance
may answer correctly while appearing inaccessible. Future protocols can pair
provenance with causal interventions, such as removing one gold fragment,
counterfactually changing a value, or requiring evidence citations before the
answer.

\subsection{Model and Infrastructure Limitations}

The main comparison uses one answer model across the end-to-end configurations, but
conclusions may change with stronger or differently trained multimodal models.
Provider-hosted APIs can change serving kernels, templates, quantization, or
rate limits without changing a public model name. Run manifests reduce this
risk but cannot fully reconstruct a closed service. Captioning also introduces
a common model-dependent bottleneck for text-only memory systems.

Strict accuracy compresses partial progress into a binary label. This is
appropriate for the benchmark's answer requirements but can hide near-miss
reasoning. Future work can add structured component scores, calibrated
abstention metrics, retrieval latency, storage cost, token cost, and memory
construction time. Repeated runs and broader backbone sweeps would separate
architecture effects from model variance more fully.

\subsection{Future Benchmark Extensions}

Four extensions are especially promising. First, a causal evidence-use split
could perturb retrieved values while keeping topics constant, directly testing
whether the answer follows memory rather than priors. Second, an interactive
protocol could ask systems to request missing media or clarification. Third,
privacy and deletion tasks could verify whether a framework removes specified
facts from all derived memories and indexes. Fourth, a continually growing
stream could measure maintenance cost and catastrophic interference over
months of simulated interaction.

The task taxonomy can also support capability-adaptive systems. Since no method
dominates all dimensions, an agent may route dense documents to faithful
caption retrieval, videos to native multimodal retrieval, and update-sensitive
questions to explicit memory with provenance. Such routing should be evaluated
under a fixed compute budget to avoid trading accuracy for unbounded model
calls.

\section{Ethics, Responsible Use, and AI-Assistance Disclosure}
\label{sec:supp-ethics}

\subsection{Privacy and Media Provenance}

The release uses media from open-source datasets and public sources under their
applicable licenses or redistribution conditions. Package records retain source
provenance without exposing author identities or machine-local paths. Public
IDs are reindexed within each task, and auxiliary construction fields,
credentials, service identifiers, and personal filesystem information are
removed. The conversations are benchmark scenarios and should not be treated
as factual profiles of real individuals.

Dataset users remain responsible for complying with source-media licenses.
Where redistribution is restricted, the release should provide retrieval
metadata or derived features according to the source terms rather than
repackage the original asset. Sensitive-value refusal examples use synthetic
conversation content and are intended to evaluate evidence calibration, not to
encourage collection of real credentials.

\subsection{Potential Risks and Intended Use}

The benchmark is intended for research on long-term agent memory, multimodal
retrieval, evidence-grounded reasoning, and memory management. It is not a
certification that a system is safe for medical, financial, legal, or personal
data deployment. A high score does not establish privacy compliance, reliable
forgetting, or resistance to adversarial media. Models can also reproduce
biases from source datasets and carrier conversations.

Evaluation outputs may reveal weaknesses in a framework, but they should not
be used to infer abilities of an individual user or annotator. We recommend
reporting model versions, media profiles, failure counts, and provenance type
alongside scores to prevent misleading comparisons.

\subsection{Annotation Labor}

Human experts perform media inspection, sample reconstruction, evidence
annotation, translation review, and final quality control. The workflow is
designed to reserve human effort for factual and semantic decisions rather
than bulk text generation. 

\subsection{AI-Assistance Disclosure}

Language models assist candidate-event ideation, storyline abstraction,
carrier-context adaptation, translation support, captioning, and automatic
answer judging. Candidate concrete memories, questions, answers, and evidence
labels generated during ideation are discarded. Human experts reconstruct and
approve the final fine-grained task content against real media. Deterministic
scripts perform injection, ID mapping, length pruning, validation, and metric
calculation. No model is treated as the sole authority for benchmark ground
truth.

\end{document}